%% file: arxiv/arxiv.tex
\documentclass[11pt]{article}
\usepackage[preprint]{acl}
\usepackage{times}
\usepackage{latexsym}
\usepackage[T1]{fontenc}
\usepackage[utf8]{inputenc}
\usepackage{microtype}
\usepackage{inconsolata}
\usepackage{graphicx}
\usepackage{multirow}
\usepackage{amsmath}
\usepackage{makecell}
\usepackage{booktabs}
\usepackage{algorithm}
\usepackage{algpseudocode}
\usepackage{colortbl}

\title{AgentApp: Bridging Personalized and Collective Patterns for Mobile App Usage Prediction via Collaborative LLM Agents}
\vspace{-4mm}

\author{
    Bo Liu$^{1}$,
    Tong Li$^{1}$,
    Miao Xiao$^{1}$,
    Lik-Hang Lee$^{2}$,
    Ning Yang$^{3}$,
    Zhu Xiao$^{1}$,
    Zhuo Tang$^{1}$,
    Kenli Li$^{1}$ \\
    $^{1}$Hunan University \\
    $^{2}$The Hong Kong Polytechnic University \\
    $^{3}$Institute of Automation, Chinese Academy of Sciences
}
\vspace{-4mm}

\begin{document}

\maketitle

\begin{abstract}
Mobile applications serve as essential gateways to daily services, making accurate usage prediction critical for enhancing service quality and responsiveness. In this paper, we propose AgentApp, a center-user multi-agent framework that bridges personalized and collective patterns via adaptive collaboration. Specifically, AgentApp employs a collective pattern builder on the cloud center-side to construct a behavioral knowledge base and retrieve shared usage patterns. On the local user-side, a personalized pattern profiler maintains long- and short-term memories of individual habits and intent, an app usage predictor performs context-aware reasoning by adaptively integrating collective and personalized insights, and an adaptive collaboration reflector refines the knowledge base and personalized memories while optimizing agent coordination. Evaluated on two real-world datasets, AgentApp consistently outperforms state-of-the-art baselines, with an average ACC@1 improvement of over 11\%. Further analyses demonstrate robustness and transferability, confirming that the collective knowledge base is both scalable and reusable.
\end{abstract}

\input{intro}
\input{preli}
\input{method}
\input{exp}

\section{Conclusion}
\label{conclusion}
In this paper, we propose AgentApp, a center-user multi-agent framework that bridges personalized and collective behavior patterns to predict mobile app usage through adaptive collaboration. AgentApp comprises a collective pattern builder on the cloud center-side and a personalized pattern profiler, an app usage predictor, and an adaptive collaboration reflector on each local user-side. Experiments on two real-world datasets show that AgentApp outperforms SOTA baselines. Comprehensive evaluations confirm the framework's effectiveness, robustness, transferability, and scalability. Our work highlights the potential of center-user multi-agent frameworks for app usage prediction.

\section*{Limitations}
AgentApp introduces additional inference latency and token consumption, particularly during reflection. Reducing reflection frequency can balance efficiency and prediction performance.
We validate feasibility in a simulated environment using real-world app usage data. The framework has not been tested on physical smartphones. Performance in real mobile environments remains to be evaluated.
Privacy constraints limit access to mobile app usage data, restricting our current evaluation to the Shanghai and Nanchang datasets. Cross-city results support transferability within these settings, while generalization across countries and cultures remains untested. Evaluation on datasets covering diverse national and cultural contexts is left for future work.

\section*{Ethical Considerations}
All datasets used in this study were collected with proper authorization from users and data providers. The data were de-identified before researcher access. All data are used solely for scientific research purposes.
Privacy protection is also an important consideration in the design of AgentApp.
In the proposed center-user architecture, individual behavioral records and personalized memories are stored on the user side.
Before cloud-side processing, app IDs are generalized to categories, locations to POI types, and timestamps to 30-minute bins.
Other users can only access abstract collective behavioral knowledge rather than any individual usage records.
Membership inference attack AUCs on generalized records and semantic group descriptions are near chance under the evaluated attack; this does not constitute a formal privacy guarantee (Appendix~\ref{app:privacy}).

\bibliography{ref}

\clearpage
\appendix

\noindent\textbf{Appendix Organization.}
Appendices~\ref{app:datasets}--\ref{app:implementation} provide dataset descriptions and experimental settings. Subsequent sections cover privacy, sensitivity, transferability, collective knowledge, computational cost, case studies, and reflection analyses.

\input{app}

\end{document}

%% file: intro.tex
\section{Introduction}
Mobile applications (apps) have evolved into indispensable proxies for a wide range of essential daily services, from digital payments and social networking to healthcare and entertainment~\cite{li2022smartphone, yang2023pyhealth, liu2022task,zhang2024optimizing,chen2025deeper,li2021impact}. Delivering a seamless and low-latency experience has become a paramount challenge for mobile operating systems. Mobile app usage prediction has emerged as a key solution: by forecasting the next app a user is likely to launch, the system can preload the app into memory, reducing startup latency and enhancing overall user satisfaction. 

Mobile app usage prediction aims to accurately forecast future user behavior by analyzing historical trajectories and environmental contexts. The field has evolved from early Markov-based models~\cite{shin2012understanding, huang2012predicting, parate2013practical}, which primarily estimated transition probabilities within app usage. Deep learning-based methods~\cite{sun2025appformer, zhang2023predicting, chen2019cap, khaokaew2021cosem, xia2020deepapp, huang2025predicting} emerged, characterizing the intricate relationships between spatiotemporal contexts and underlying usage intentions. Most recently, the exceptional semantic reasoning capabilities of large language models (LLMs)~\cite{lan2025open, kojima2022large, lin2024rella,lv2026reasoning,zhang2024optimizing} have motivated researchers to leverage these models to either enrich session-level behaviors with semantic insights~\cite{huang2025appgen} or serve as predictive engines~\cite{khaokaew2024maple}.

\begin{figure}[tb]
\centering
\includegraphics[width=0.95\columnwidth]{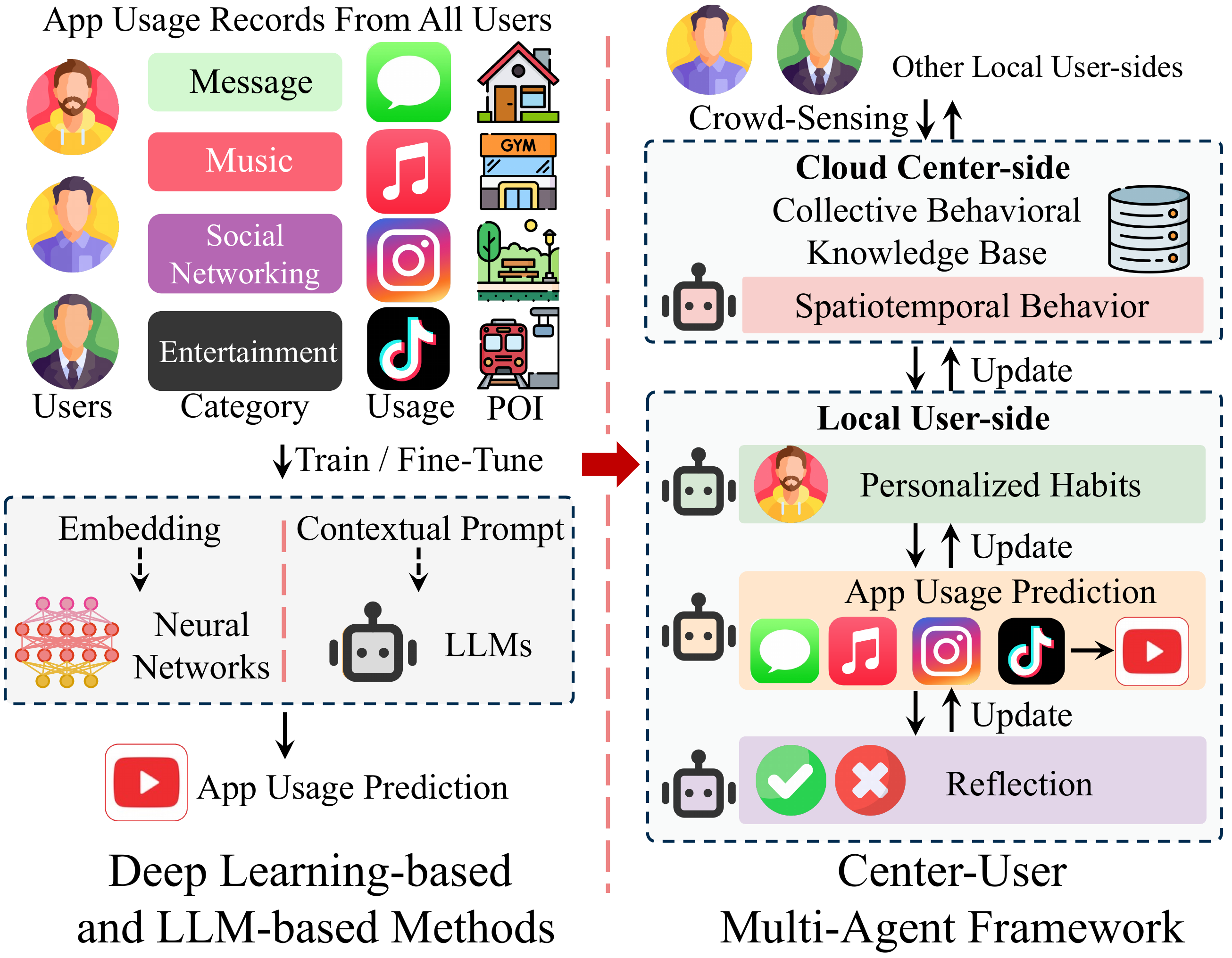}
\caption{ Comparison of previous single-predictor approaches using aggregated data from all users and the proposed center-user multi-agent framework.}
\label{fig:AgentvsNN}
\end{figure}

Despite remarkable advances, existing methods suffer from inherent structural limitations. As illustrated in Fig.~\ref{fig:AgentvsNN}, most previous approaches train a unified predictor over records from all users, which weakens deployment flexibility and may raise privacy concerns. Moreover, the knowledge learned during training is embedded in numerical latent weights, hindering the transferability and reuse of valuable behavioral insights. In addition, recent LLM-based methods\cite{chen2025deeper,ouyang2026makes} primarily focus on individual adaption, with limited consideration of the reuse of behavioral knowledge across users.
In contrast, the center-user paradigm provides a flexible framework that limits raw-data sharing by separating cloud center-side behavioral knowledge construction from local user-side personalized prediction. Users collaboratively maintain a shared behavioral knowledge base, while local prediction retrieves only summarized behavioral knowledge without directly accessing the records of other users. This paradigm naturally fits a multi-agent framework, where the center-side focuses on collective knowledge construction and each user-side independently performs reasoning. Through collaboration among specialized agents, behavioral knowledge can be explicitly shared, reused, and refined as collective intelligence rather than being only absorbed into latent model weights. Moreover, self-evaluation and iterative refinement allow agents to adjust their coordination strategies according to prediction outcomes, enabling robust adaptation to newly observed behaviors and evolving user contexts.

In this paper, we aim to develop a center-user multi-agent framework for app usage prediction. Achieving this objective requires addressing the following three core challenges.

$\bullet$ \textbf{How to effectively extract and represent collective behavioral knowledge?}
Mobile app usage exhibits inherent spatiotemporal patterns across the population, which are crucial for robust prediction. The challenge lies in enabling agents to extract generalizable insights from massive, cross-user datasets and structure this collective knowledge in an explicit, reusable format. Thus, agents can actively share and reference collective behavioral knowledge during inference.

$\bullet$ \textbf{How to coordinate personalized user intent with collective behavioral patterns?}
App usage is also strongly shaped by individual habits, short-term shifts in intent, and personal preferences. However, collective patterns and personalized habits operate at different granularities and can occasionally conflict. Therefore, the second challenge is to orchestrate collaboration between agents analyzing collective patterns and those focusing on personalized signals. 

$\bullet$ \textbf{How to establish an adaptive collaboration mechanism for robust prediction?} In a multi-agent framework, the reliability of specialized agents can vary across scenarios. Predefined coordination schemes often fail to capture these nuances. The challenge is to design a mechanism that enables adaptive updates, enabling agents to dynamically adjust their influence and coordination strategies. The framework can then resolve ambiguities during prediction while continuously evolving to deliver increasingly robust performance.

To address the challenges, we propose AgentApp, a center-user multi-agent framework that bridges personalized and collective patterns for app usage prediction.
AgentApp consists of a cloud center-side and local user-sides. On the \textbf{center-side}, a collective pattern builder maintains a behavioral knowledge base for representing shared app usage behavioral patterns. On each \textbf{user-side}, a personalized pattern profiler stores long- and short-term user memories to summarize personalized habits and intent; an app usage predictor coordinates collective and personalized patterns to predict the next app; and an adaptive collaboration reflector evaluates performance and generates reflection signals to dynamically adapt collaboration within the framework, enabling continuous self-evolution over time for robust prediction.
Specifically, the collective pattern builder extracts behavioral patterns from crowd-sensed data and transforms them into natural-language descriptions, converting raw data into shared, high-level insights, and addressing the \textbf{first} challenge.
In parallel, the personalized pattern profiler maintains long- and short-term memories on the local device of individual users to summarize the user's dynamic preferences and intent. The app usage predictor then employs an adaptive collaboration mechanism to jointly consider collective patterns and personalized characteristics and infer the next app, addressing the \textbf{second} challenge.
The adaptive collaboration reflector generates reflection signals for other agents based on their performance after each prediction. By refining semantic descriptions in the collective knowledge base, optimizing how the profiler captures user memories, and modulating agent coordination strategies, the system ensures robust predictions, addressing the \textbf{third} challenge.
Extensive experimental results show that AgentApp consistently outperforms state-of-the-art baselines by an average of 11.22\% in ACC@1 on Shanghai and Nanchang. Further analyses verify the framework's effectiveness, robustness, and transferability.

%% file: preli.tex
\section{Preliminaries}
\label{preliminaries}

\subsection{Mobile App Usage Behavior}
\begin{figure}[tb]
    \centering
    \includegraphics[width=0.95\columnwidth]{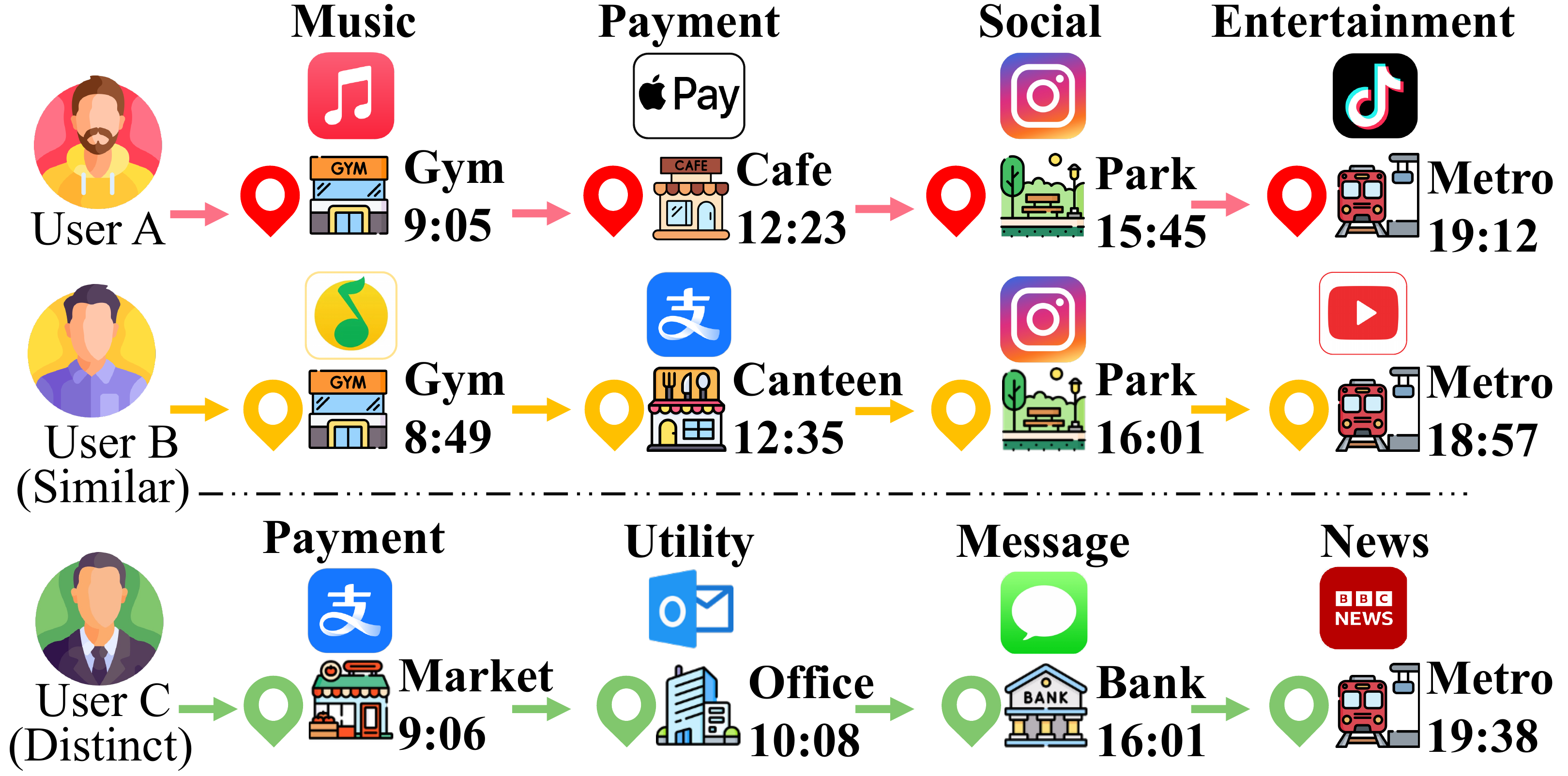}
    \caption{Mobile app usage behavior. User A and User B exhibit similar leisure-oriented behavior patterns, while User C demonstrates a distinct work-oriented behavior pattern.}
    \label{fig:behaviour_pattern}
\end{figure}

App usage behavior consists of a series of events recording which apps a user uses, when, and where. These behaviors are influenced by daily routines and functional requirements associated with spatiotemporal conditions. Prior studies~\cite{li2021understanding,cheng2023mobile,ouyang2026makes,li2020extent,li2020apps} have shown that under similar spatiotemporal contexts, human app usage behaviors exhibit recurring regularities and shared patterns. As illustrated in Fig.~\ref{fig:behaviour_pattern}, users A and B follow consistent behavioral trajectories: both engage in morning fitness accompanied by music apps and conclude their day with evening commutes paired with entertainment apps. Despite minor variations in specific locations or timestamps, their behaviors share fundamental activity transitions and dominant app categories, characterizing a `leisure-oriented’ pattern group. Conversely, user C's usage behavior reflects a `work-oriented’ pattern, characterized by distinct transitions and app preferences. These examples show that app usage in similar contexts tends to converge on common behavioral archetypes, whereas usage in disparate contexts produces distinct signatures~\cite{li2023you,li2021finding,fan2021understanding,wang2019modeling,lyu2026personalalign}. Modeling these collective regularities within the same pattern group can provide critical insights into and predictions of usage dynamics beyond individual-level variations.

\subsection{Problem Definition}
Given historical app usage behaviors and contextual information, the goal of mobile app usage prediction is to estimate which app a user will launch next.
Mathematically, the mobile app usage behavior of a user $u$ is represented as:
\begin{equation}
S_T^u = \{ s_1^u, s_2^u, \ldots, s_T^u \},
\end{equation}
where $T$ denotes the sequence length of app usage behavior, and each usage event $s_i^u$ is defined as:
\begin{equation}
s_i^u = (l_i^u, t_i^u, a_i^u),
\end{equation}
where $l_i^u$ denotes the location, $t_i^u$ denotes the timestamp, and $a_i^u$ denotes the accessed app.
Given the historical app usage behavior $S^u_{T-1}$ and the current spatiotemporal context $(l^u_{T}, t^u_{T})$, the objective is to design a model $f(\cdot)$ that predicts the next app usage $\hat{a}^u_{T}$:
\begin{equation}
    \hat{a}^u_{T} = f(S^u_{T-1}, l^u_{T}, t^u_{T}).
\end{equation}

%% file: method.tex
\section{AgentApp}
\label{sec:method}

\subsection{Framework Overview}
\begin{figure*}[t]
    \centering
    \includegraphics[width=0.95\textwidth]{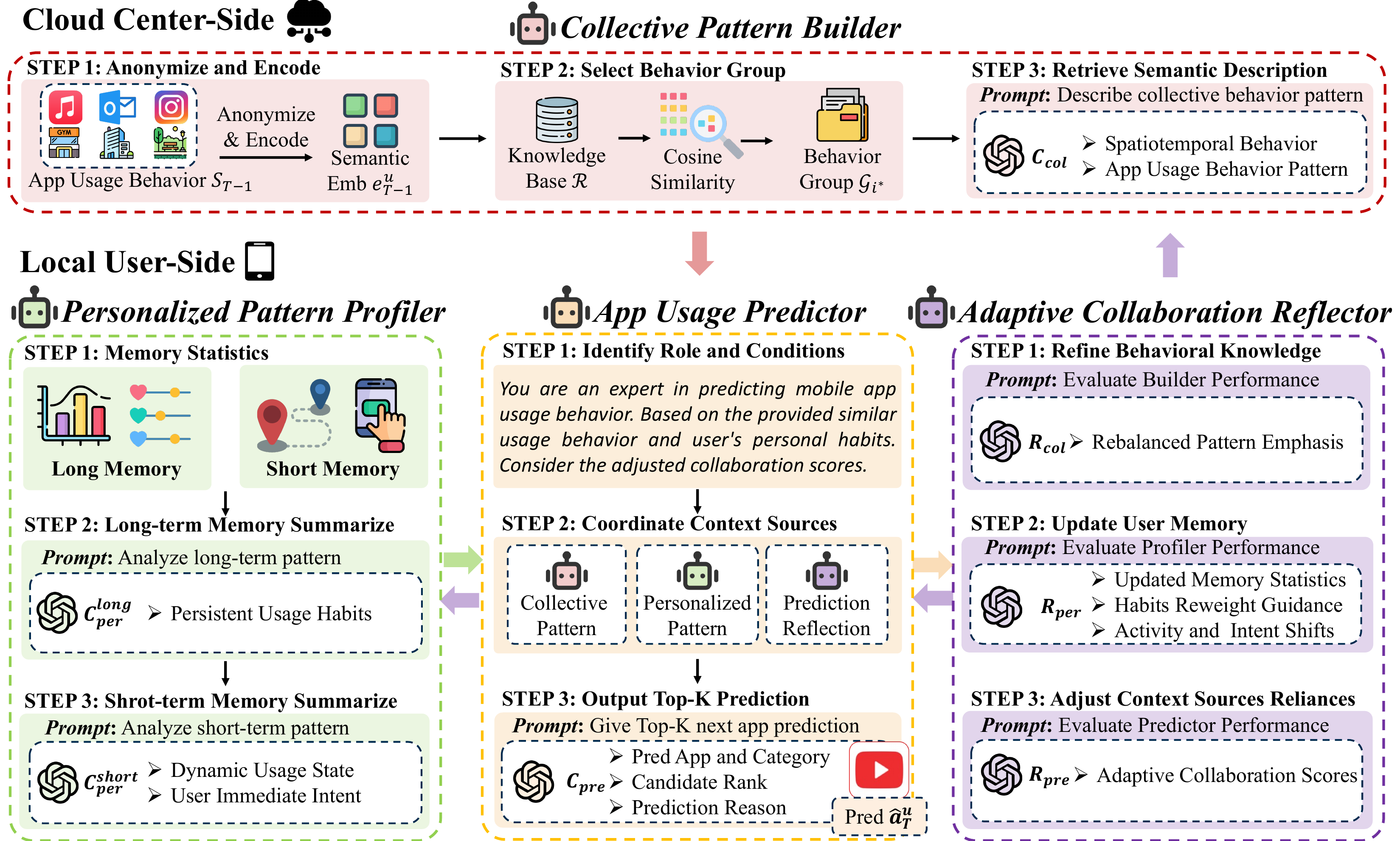}
    \caption{Framework overview of AgentApp, which consists of four collaborative agents: a collective pattern builder, a personalized pattern profiler, an app usage predictor, and an adaptive collaboration reflector.}
    \label{fig:framework}
\end{figure*}

The framework of AgentApp is illustrated in Fig.~\ref{fig:framework}. AgentApp consists of a cloud center-side and local user-sides.
On the \textbf{cloud center-side}, a collective pattern builder maintains a collective behavioral knowledge base where human app usage behaviors are organized in groups to represent shared collective behavioral patterns.
On each \textbf{local user-side}, a personalized pattern profiler provides personalized patterns by capturing long-term usage preferences and short-term intent shifts; an app usage predictor integrates collective behavioral patterns and personalized user intents and performs adaptive reasoning to predict which app the user will open next; 
and an adaptive collaboration reflector evaluates agent performance and generates reflection signals, refining agents' reasoning processes and dynamically adjusting their coordination.

\subsection{Collective Pattern Builder}
On the cloud center-side, the collective pattern builder constructs a collective behavioral knowledge base and distills semantic descriptions of shared app usage patterns. After collecting de-identified records from multiple users through crowdsensing, the builder clusters semantically similar behaviors into distinct pattern groups and generates textual summaries. During inference, the builder compares the observed behavior with patterns in the knowledge base and delivers collective behavioral insights to the app usage predictor on the local user-side. Furthermore, reflection signals from the adaptive collaboration reflector guide the builder in refining or expanding the knowledge base as new data arrive. This design enables AgentApp to use collective behavioral regularities while maintaining an evolving knowledge repository.

\subsubsection{Knowledge Base Construction}
\begin{figure}[tb]
    \centering
    \includegraphics[width=\columnwidth]{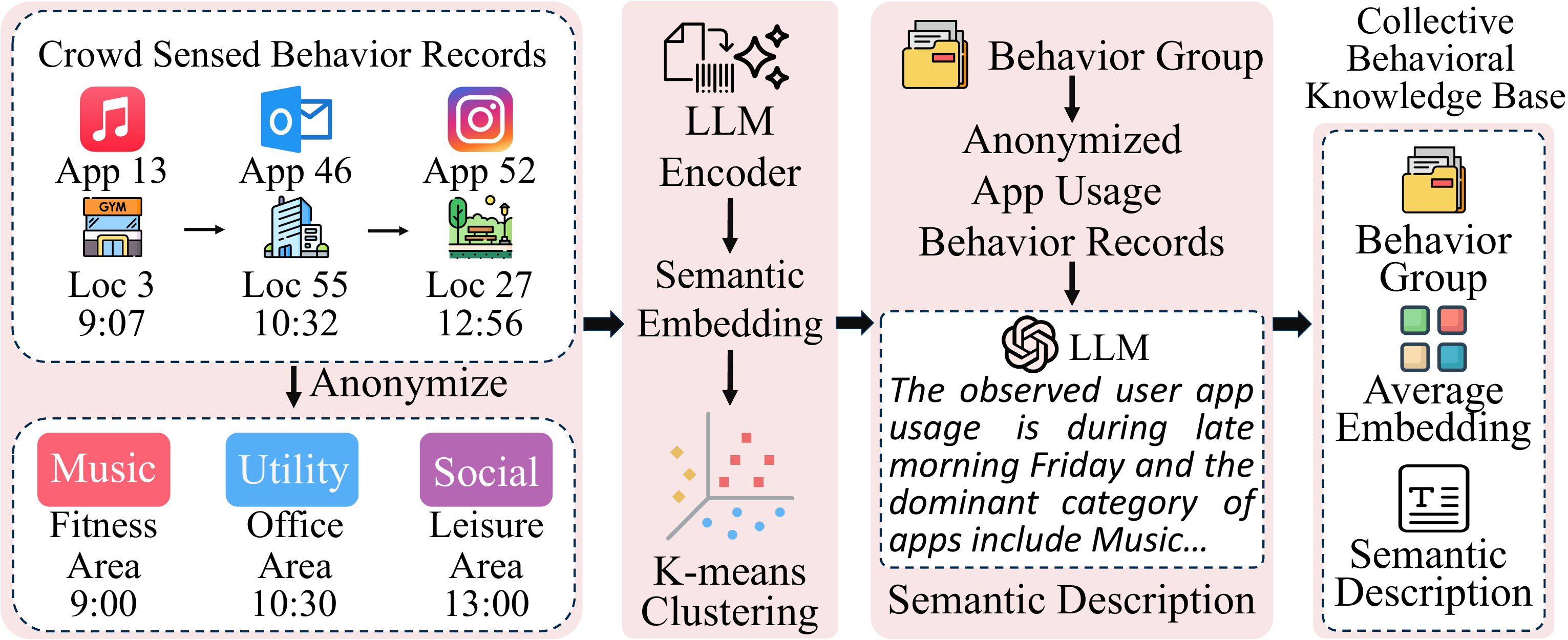}
    \caption{The collective behavioral knowledge base.}
    \label{fig:kb_construction}
\end{figure}

The collective behavioral knowledge base $\mathcal{R}$ organizes app usage behaviors and enables the group-level behavior retrieval for downstream prediction. The knowledge base construction is illustrated in Fig.~\ref{fig:kb_construction}. To mitigate privacy risks during crowdsensing, the records of each user $u'$ reported are generalized by mapping exact locations to regional point-of-interest (POI) types, timestamps to discrete intervals defined by the time window $\Delta T_{\text{disc}}$, and app IDs to broader app categories.
After receiving an app usage sequence, an LLM encoder transforms it into a semantic embedding $e^{u'}_T$ and the builder employs k-means clustering to identify $K_{\mathrm{group}}$ clusters. This classifies behaviors into groups, within which behaviors share common patterns. For each behavior group $\mathcal{G}_i$, we calculate the mean embedding $\bar{e}_i$ and propose a sampling strategy where a predefined center ratio $R_{\text{center}}$ guides the builder to select $N_{\mathrm{seq}}$ usage behaviors that cover both core patterns and variations based on cosine similarity. These representative behaviors are then provided to an LLM to generate a natural-language description, $\mathrm{Desc}_i$. The knowledge base is defined as:
\begin{equation}
    \mathcal{R} = \{ (\mathcal{G}_i, \bar{e}_i, \mathrm{Desc}_i ) \}_{i=1}^{K_{\mathrm{group}}}.
\end{equation}
Furthermore, guided by reflection signals, the builder continuously refines or expands $\mathcal{R}$ through ongoing crowdsensing.
For cold-start users, the most frequent matching pattern is selected; as user history accumulates, emerging patterns update the base and personalized retrieval becomes available.

\subsubsection{Collective Pattern Retrieval}
The builder identifies the group whose behavioral pattern most closely matches the observed usage behavior $S^u_{T-1}$, retrieves the corresponding semantic description, and sends it to the local user-side. Specifically, the builder first encodes the observed behavior $S^u_{T-1}$ into a semantic embedding $e_{T-1}^u$ and then computes the pairwise cosine similarity between $e_{T-1}^u$ and each cluster centroid $\bar{e}_i$, selecting the $i^\star$-th cluster with the highest similarity as the most relevant match:
\begin{equation}
i^{\star} = \mathop{\mathrm{arg\,max}}\limits_{1 \le i \le K_{\mathrm{group}}}
\frac{\langle e^{u}_{T-1}, \bar{e}_i \rangle}
{\| e^{u}_{T-1} \|\, \| \bar{e}_i \|}.
\end{equation}
The behaviors within $\mathcal{G}_{i^\star}$ represent the collective patterns most similar to the target user's recent behavior. The builder then provides the semantic description $\mathrm{Desc}_{i^\star}$ as the collective context $C_{\mathrm{col}}$ to the app usage predictor on the local user-side.
This context $C_{\mathrm{col}}$ summarizes category-level transitions of similar behavioral archetypes. By providing population-level references, the builder supplies informative prior knowledge of collective patterns to enhance the final reasoning process.

\subsection{Personalized Pattern Profiler}
On each local user-side, a personalized pattern profiler maintains long- and short-term user memory, capturing personalized preferences and recent behavioral transitions. This profiling enables the app usage predictor to incorporate customized behavioral patterns.
The long-term memory tracks persistent usage habits such as usage frequency of categories or specific apps across various locations and times. Memory size $M_{\text{size}}$ determines the number of retained categories and apps. Given the spatiotemporal context $(l^u_T, t^u_T)$, the profiler retrieves the long-term memory statistics $\mathcal{M}_{\mathrm{long}}^u(l^u_{T}, t^u_{T})$. The short-term memory records the observed app usage behavior $S^u_{T-1}$, capturing dynamic usage states, the user's immediate intent, and behavioral shifts.
The profiler leverages an LLM to distill memories into natural-language summaries. The LLM processes structured long- and short-term memory into concise summaries $C_{\mathrm{per}}^{\mathrm{long}}$ and $C_{\mathrm{per}}^{\mathrm{short}}$, which constitute the personalized pattern context $C_{\mathrm{per}}$ for the predictor. Furthermore, guided by reflection signals, the profiler continuously refines memory based on newly observed behaviors. This iterative update mechanism ensures increasingly accurate and personalized contextual summaries for future predictions.

\subsection{App Usage Predictor}
On each local user-side, an app usage predictor integrates collective behavioral patterns and personalized user intent to generate predictions. To enhance robustness, the predictor utilizes reflection signals from the adaptive collaboration reflector to dynamically calibrate reliance on contextual sources.
During inference, the predictor jointly analyzes the collective pattern knowledge $C_{\mathrm{col}}$ and the personalized pattern context $C_{\mathrm{per}}$. The collaboration scores and semantic feedback from the previous reflection signal $R_{\mathrm{app}}^{T-1}$ guide the integration of contextual sources, with higher scores indicating greater reliance on the corresponding sources.
Guided by the adaptive collaboration mechanism, the predictor synthesizes insights from other agents to estimate the user's next application. The predictor generates a prediction result $C_{\mathrm{app}}$, which comprises the top-$K$ candidate apps $\hat{a}_T^{u,(j)}$ alongside interpretable reasoning $r_T^{(j)}$:
\begin{equation}
C_{\mathrm{app}} = \{(\hat{a}_T^{u,(j)}, r_T^{(j)})\}_{j=1}^K.
\end{equation}
The predictor jointly captures persistent habits and personalized transient intent, while adaptive collaboration balances collective regularities with individual preferences.

\subsection{Adaptive Collaboration Reflector}
On each local user-side, an adaptive collaboration reflector coordinates agent interactions based on prediction performance. Once the ground truth is observed, the reflector leverages an LLM to assess source-specific correctness, evidence quality, and historical performance:
\begin{equation}
\begin{aligned}
(R_{\mathrm{col}}^T,R_{\mathrm{per}}^T,R_{\mathrm{app}}^T) =\mathrm{LLM}(C_{\mathrm{col}},C_{\mathrm{per}},C_{\mathrm{app}},a_T^u),
\end{aligned}
\end{equation}
The inputs comprise the collective context, personalized context, prediction result, and ground-truth app. The signals $R_{\mathrm{col}}^T$ and $R_{\mathrm{per}}^T$ provide textual guidance. The signals refine collective knowledge, personalized memories, and agent collaboration.

\subsubsection{Collective Pattern Reflection}
Collective pattern reflection aims to refine the semantic descriptions within $\mathcal{R}$, thereby enhancing collective contexts for future predictions. The reflector assesses the contribution of $C_{\mathrm{col}}$ and sends a reflection signal $R_{\mathrm{col}}$ to the cloud center-side, guiding the builder to reinforce informative spatiotemporal regularities and salient app categories. Following global synchronization, the builder regenerates an updated description $\mathrm{Desc}_{i^\star}'$ based on the collected reflection signals.

\begin{table*}[tb]
\centering
\resizebox{\linewidth}{!}{
\begin{tabular}{c|ccccccc|cccc}
\toprule
\multirow{2}{*}{\raisebox{-0.1\height}{\textbf{Methods}}} &
\multicolumn{7}{c|}{App Prediction} &
\multicolumn{4}{c}{App Category Prediction} \\
\cmidrule(lr){2-8} \cmidrule(lr){9-12}
& ACC@1 & ACC@3 & ACC@5 & MRR@3 & MRR@5 & NDCG@3 & NDCG@5 & ACC@1 & ACC@3 & MRR@3 & NDCG@3 \\
\midrule
\multicolumn{12}{c}{\textbf{Shanghai}} \\
\midrule
AppUsage2Vec & 0.3479$_{\pm 0.0035}$ & 0.5556$_{\pm 0.0023}$ & 0.6767$_{\pm 0.0014}$ & 0.4427$_{\pm 0.0010}$ & 0.4692$_{\pm 0.0009}$ & 0.4718$_{\pm 0.0015}$ & 0.5207$_{\pm 0.0011}$ & 0.5335$_{\pm 0.0043}$ & 0.6754$_{\pm 0.0018}$ & 0.5944$_{\pm 0.0009}$ & 0.6151$_{\pm 0.0013}$ \\
CoSEM & 0.3444$_{\pm 0.0026}$ & 0.5769$_{\pm 0.0016}$ & 0.6842$_{\pm 0.0011}$ & 0.4575$_{\pm 0.0016}$ & 0.4796$_{\pm 0.0021}$ & 0.4886$_{\pm 0.0008}$ & 0.5307$_{\pm 0.0020}$ & 0.5284$_{\pm 0.0035}$ & 0.6764$_{\pm 0.0012}$ & 0.6002$_{\pm 0.0010}$ & 0.6200$_{\pm 0.0011}$ \\
CADHG & 0.3485$_{\pm 0.0029}$ & 0.5690$_{\pm 0.0014}$ & 0.6680$_{\pm 0.0019}$ & 0.4427$_{\pm 0.0019}$ & 0.4654$_{\pm 0.0016}$ & 0.4750$_{\pm 0.0013}$ & 0.5159$_{\pm 0.0018}$ & 0.5148$_{\pm 0.0046}$ & 0.6639$_{\pm 0.0020}$ & 0.5877$_{\pm 0.0014}$ & 0.6076$_{\pm 0.0014}$ \\
IntentApp & 0.3987$_{\pm 0.0040}$ & \underline{0.6565$_{\pm 0.0032}$} & \underline{0.7455$_{\pm 0.0012}$} & 0.4917$_{\pm 0.0009}$ & \underline{0.5109$_{\pm 0.0013} $} & \underline{0.5332$_{\pm 0.0014}$ } & \underline{0.5688$_{\pm 0.0009}$ } & 0.5505$_{\pm 0.0021}$ & 0.7509$_{\pm 0.0007}$ & 0.6307$_{\pm 0.0008}$ & 0.6612$_{\pm 0.0006}$  \\
SMAUG & 0.3799$_{\pm 0.0032}$ & 0.5987$_{\pm 0.0008}$ & 0.7159$_{\pm 0.0008}$ & 0.4556$_{\pm 0.0019}$ & 0.4819$_{\pm 0.0019}$ & 0.4915$_{\pm 0.0015}$ & 0.5393$_{\pm 0.0019}$ & 0.5336$_{\pm 0.0046}$ & 0.7698$_{\pm 0.0008}$ & \underline{0.6384$_{\pm 0.0022}$} & 0.6722$_{\pm 0.0017}$ \\
MAPLE & \underline{0.4103$_{\pm 0.0045}$} & 0.6465$_{\pm 0.0022}$ & 0.7229$_{\pm 0.0021}$ & \underline{0.4940$_{\pm 0.0018}$} & 0.5098$_{\pm 0.0018}$ & 0.5323$_{\pm 0.0018}$ & 0.5623$_{\pm 0.0023}$ & \underline{0.5523$_{\pm 0.0039}$} & \underline{0.7895$_{\pm 0.0013}$} & 0.6367$_{\pm 0.0009}$ & \underline{0.6751$_{\pm 0.0009}$} \\
PIGEON & 0.3812$_{\pm 0.0028}$ & 0.5916$_{\pm 0.0009}$ & 0.7302$_{\pm 0.0018}$ & 0.4665$_{\pm 0.0018}$ & 0.4942$_{\pm 0.0014}$ & 0.4983$_{\pm 0.0013}$ & 0.5519$_{\pm 0.0012}$ & 0.5271$_{\pm 0.0033}$ & 0.6407$_{\pm 0.0012}$ & 0.5812$_{\pm 0.0014}$ & 0.5967$_{\pm 0.0013}$ \\
\rowcolor{gray!20}
AgentApp & \textbf{0.4502$_{\pm 0.0043}$} & \textbf{0.7126$_{\pm 0.0023}$} & \textbf{0.7824$_{\pm 0.0019}$} & \textbf{0.5595$_{\pm 0.0020}$} & \textbf{0.5763$_{\pm 0.0015}$} & \textbf{0.5986$_{\pm 0.0023}$} & \textbf{0.6280$_{\pm 0.0021}$} & \textbf{0.6051$_{\pm 0.0037}$} & \textbf{0.8209$_{\pm 0.0021}$} & \textbf{0.6875$_{\pm 0.0019}$} & \textbf{0.7212$_{\pm 0.0013}$} \\
\midrule
\emph{Improvement} & +9.72\% & +8.55\% & +4.95\% & +13.26\% & +12.80\% & +12.27\% & +10.41\% & +9.56\% & +3.98\% & +7.69\% & +6.83\% \\
\midrule
\multicolumn{12}{c}{\textbf{Nanchang}} \\
\midrule
AppUsage2Vec & 0.2303$_{\pm 0.0037}$ & 0.4022$_{\pm 0.0015}$ & 0.4685$_{\pm 0.0017}$ & 0.3097$_{\pm 0.0021}$ & 0.3263$_{\pm 0.0019}$ & 0.3336$_{\pm 0.0013}$ & 0.3622$_{\pm 0.0012}$ & 0.2992$_{\pm 0.0034}$ & \underline{0.5948$_{\pm 0.0010}$} & 0.4273$_{\pm 0.0014}$ & 0.4702$_{\pm 0.0009}$ \\
CoSEM & 0.2518$_{\pm 0.0033}$ & 0.4382$_{\pm 0.0016}$ & 0.4768$_{\pm 0.0015}$ & 0.3382$_{\pm 0.0019}$ & 0.3478$_{\pm 0.0013}$ & 0.3641$_{\pm 0.0010}$ & 0.3806$_{\pm 0.0012}$ & 0.3140$_{\pm 0.0041}$ & 0.5713$_{\pm 0.0014}$ & 0.4028$_{\pm 0.0019}$ & 0.4450$_{\pm 0.0011}$ \\
CADHG & 0.2363$_{\pm 0.0040}$ & 0.4374$_{\pm 0.0022}$ & 0.5591$_{\pm 0.0012}$ & 0.3240$_{\pm 0.0017}$ & 0.3517$_{\pm 0.0016}$ & 0.3531$_{\pm 0.0010}$ & 0.4031$_{\pm 0.0018}$ & 0.3179$_{\pm 0.0032}$ & 0.5870$_{\pm 0.0017}$ & 0.4338$_{\pm 0.0009}$ & 0.4730$_{\pm 0.0010}$ \\
IntentApp & 0.2710$_{\pm 0.0016}$ & 0.4398$_{\pm 0.0013}$ & 0.5557$_{\pm 0.0009}$ & 0.3352$_{\pm 0.0016}$ & 0.3594$_{\pm 0.0008} $ & 0.3616$_{\pm 0.0013}$  & 0.4074$_{\pm 0.0004}$  & 0.3111$_{\pm 0.0028}$ & 0.5903$_{\pm 0.0019}$ & 0.4417$_{\pm 0.0011}$ & 0.4802$_{\pm 0.0006}$  \\
SMAUG & 0.2649$_{\pm 0.0027}$ & 0.4137$_{\pm 0.0010}$ & \underline{0.5681$_{\pm 0.0023}$} & 0.3293$_{\pm 0.0017}$ & 0.3673$_{\pm 0.0017}$ & 0.3509$_{\pm 0.0012}$ & 0.4169$_{\pm 0.0012}$ & \underline{0.3332$_{\pm 0.0043}$} & 0.5749$_{\pm 0.0012}$ & \underline{0.4481$_{\pm 0.0009}$} & 0.4810$_{\pm 0.0006}$ \\
MAPLE & \underline{0.2762$_{\pm 0.0040}$} & \underline{0.4582$_{\pm 0.0014}$} & 0.5550$_{\pm 0.0009}$ & \underline{0.3545$_{\pm 0.0019}$} & \underline{0.3769$_{\pm 0.0013}$} & \underline{0.3811$_{\pm 0.0019}$} & \underline{0.4212$_{\pm 0.0011}$} & 0.3021$_{\pm 0.0038}$ & 0.5914$_{\pm 0.0009}$ & 0.4452$_{\pm 0.0017}$ & \underline{0.4834$_{\pm 0.0017}$} \\
PIGEON & 0.2719$_{\pm 0.0025}$ & 0.4021$_{\pm 0.0018}$ & 0.5449$_{\pm 0.0021}$ & 0.3281$_{\pm 0.0009}$ & 0.3600$_{\pm 0.0009}$ & 0.3471$_{\pm 0.0011}$ & 0.4052$_{\pm 0.0008}$ & 0.2839$_{\pm 0.0040}$ & 0.5619$_{\pm 0.0013}$ & 0.4129$_{\pm 0.0021}$ & 0.4514$_{\pm 0.0018}$ \\
\rowcolor{gray!20}
AgentApp & \textbf{0.3113$_{\pm 0.0040}$} & \textbf{0.5190$_{\pm 0.0023}$} & \textbf{0.6360$_{\pm 0.0019}$} & \textbf{0.3850$_{\pm 0.0013}$} & \textbf{0.4121$_{\pm 0.0023}$} & \textbf{0.4187$_{\pm 0.0017}$} & \textbf{0.4672$_{\pm 0.0016}$} & \textbf{0.3678$_{\pm 0.0034}$} & \textbf{0.6468$_{\pm 0.0017}$} & \textbf{0.4962$_{\pm 0.0021}$} & \textbf{0.5351$_{\pm 0.0014}$} \\
\midrule
\emph{Improvement} & +12.71\% & +13.27\% & +11.95\% & +8.60\% & +9.34\% & +9.87\% & +10.92\% & +10.38\% & +8.74\% & +10.73\% & +10.70\% \\
\bottomrule
\end{tabular}
}
\caption{Overall app prediction and app category prediction performance on the Shanghai and Nanchang datasets. Bold indicates the best result, and underlining denotes the second-best.}
\label{tab:baseline}
\end{table*}

\subsubsection{Personalized Pattern Reflection}
Personalized pattern reflection optimizes how the profiler summarizes user memory based on prior performance. After each prediction, the profiler updates the long- and short-term memories with the ground truth $a_T^u$, while the reflector evaluates the effectiveness of $C_{\mathrm{per}}$ and generates reflection signals $R_{\mathrm{per}}$. Long-term reflection guides the LLM to reweight persistent app categories and habits, while short-term reflection emphasizes recent activity shifts and intent transitions, ensuring that personalized representations remain consistent with evolving user behavior.

\subsubsection{App Usage Prediction Reflection}
App usage prediction reflection facilitates adaptive collaboration among agents. Based on current predictions, contextual evidence, and historical performance, the reflector iteratively updates $R_{\mathrm{app}}^T=(G^T,\mathbf{s}^T)$, where $G^T$ denotes semantic guidance and $\mathbf{s}^T$ represents adaptive reliance scores for collective, long-term, and short-term contexts. Both are incorporated into the next prediction prompt to guide contextual reasoning, rather than performing numerical reranking of predicted apps.

%% file: exp.tex
\section{Experiments}
\label{experiments}
In this section, we conduct extensive experiments on two real-world datasets of mobile app usage to evaluate the performance of AgentApp.

\subsection{Experimental Settings}
\subsubsection{Dataset}
We evaluate the performance of AgentApp on Shanghai and Nanchang mobile app usage datasets, which were collected by major service providers over a one-week period, covering the respective metropolitan areas. Each record corresponds to an app usage event and consists of an anonymized user identifier, a timestamp, a location ID, the accessed app, and its category.
Appendix~\ref{app:datasets} provides detailed descriptions and statistics.
All data were de-identified before access. Additional privacy protection and membership inference results are detailed in Appendix~\ref{app:privacy}. 

\subsubsection{Baselines and Experimental Settings}
We compare AgentApp with SOTA baselines, including the deep learning method AppUsage2Vec~\cite{zhao2019appusage2vec}, context-aware methods CoSEM~\cite{khaokaew2021cosem}, CADHG~\cite{huang2025predicting}, and IntentApp~\cite{shen2026intentapp}, and LLM-based methods SMAUG~\cite{huang2025smaug}, MAPLE~\cite{khaokaew2024maple}, and PIGEON~\cite{lan2025open}.
All baselines share identical settings and online access, with LLM-based methods using GPT-4o without fine-tuning.
We evaluate performance using accuracy at $K$ (ACC@K), mean reciprocal rank (MRR@K), and normalized discounted cumulative gain (NDCG@K).
Baseline descriptions, the backbone comparison, metric definitions, and implementation details with source code are provided in Appendices~\ref{app:baselines}, \ref{app:maple_backbone}, \ref{app:metrics}, and \ref{app:implementation}, respectively.

\subsection{Experimental Performance}
\subsubsection{Overall Performance}
Table~\ref{tab:baseline} reports the overall app usage prediction performance of AgentApp and SOTA baselines.
Overall, AgentApp achieves consistent improvements across both datasets.
AgentApp significantly outperforms the strongest baselines ($p<0.05$), with 95\% confidence intervals for performance differences excluding zero.
Compared with SMAUG, AgentApp further improves app prediction MRR@3 by $16.91\%$ on Nanchang, benefiting from the reflection-driven adaptive collaboration mechanism that continuously refines and coordinates contextual information.
Compared with MAPLE, AgentApp achieves an ACC@1 improvement of $12.71\%$ on Nanchang by replacing single black-box LLM inference with structured multi-agent reasoning that integrates multiple contextual sources in a controllable and interpretable manner.
AgentApp also surpasses PIGEON, which combines collective behavioral knowledge with an LLM, improving ACC@5 by $16.72\%$ on Nanchang.
These gains support the benefits of integrating collective and personalized contexts through reflection-driven collaboration.

\begin{table}[t]
\centering
\footnotesize
\setlength{\tabcolsep}{2pt}
\resizebox{0.85\columnwidth}{!}{%
\begin{tabular}{l|ccc|ccc}
\toprule
\multirow{2}{*}{\textbf{Variants}} &
\multicolumn{3}{c|}{\textbf{Shanghai}} &
\multicolumn{3}{c}{\textbf{Nanchang}} \\
\cmidrule(lr){2-4} \cmidrule(lr){5-7}
& ACC@1 & ACC@3 & MRR@5 & ACC@1 & ACC@3 & MRR@5 \\
\midrule
w/o Collective & 0.4027 & 0.6710 & 0.5362 & 0.2816 & 0.4859 & 0.3890 \\
w/o Long-term & 0.3890 & 0.6404 & 0.4924 & 0.2650 & 0.4650 & 0.3663 \\
w/o Short-term & 0.4214 & 0.6953 & 0.5418 & 0.2984 & 0.4943 & 0.3939 \\
w/o Reflector & 0.3988 & 0.6753 & 0.5233 & 0.2799 & 0.4840 & 0.3795 \\
\midrule
Single-agent & 0.4011 & 0.6808 & 0.5299 & 0.2789 & 0.4919 & 0.3767 \\
Rule-weighting & 0.3873 & 0.6667 & 0.4925 & 0.2880 & 0.4847 & 0.3891 \\
Det-Collective & 0.4360 & 0.7010 & 0.5595 & 0.2975 & 0.4960 & 0.3701 \\
w/o scores & 0.4317 & 0.7002 & 0.5655 & 0.2941 & 0.4945 & 0.3722 \\
w/o semantic & 0.3981 & 0.6755 & 0.5229 & 0.2709 & 0.4711 & 0.3789 \\
\midrule
\rowcolor{gray!20}
AgentApp & \textbf{0.4502} & \textbf{0.7126} & \textbf{0.5763} & \textbf{0.3113} & \textbf{0.5190} & \textbf{0.4121} \\
\bottomrule
\end{tabular}
}
\caption{Ablation analysis of AgentApp on the Shanghai and Nanchang datasets. Bold indicates the best result.}
\label{tab:ablation}
\end{table}

\subsubsection{Ablation Analysis}
To quantify the contribution of each component, we compare AgentApp with four component-removal variants: \textbf{w/o Collective} (removes collective patterns), \textbf{w/o Long-term} (removes long-term habits), \textbf{w/o Short-term} (removes dynamic intent), and \textbf{w/o Reflector} (disables adaptive collaboration). As shown in Table~\ref{tab:ablation}, removing any component degrades performance, with w/o Long-term causing the largest drop, highlighting the importance of persistent usage habits. Furthermore, on both datasets, AgentApp outperforms \textbf{Single-agent} with identical contexts and comparable token budgets, as well as \textbf{Rule-weighting} that adjusts scores based on predefined rules. Inferior performance of \textbf{Det-Collective} demonstrates the value of LLM-based collective behavioral semantic analysis. Removing semantic feedback (\textbf{w/o semantic}) causes larger ACC@1 and ACC@3 drops than removing adaptive scores (\textbf{w/o scores}) on both datasets, supporting the importance of semantic feedback and the complementary benefits of adaptive scoring.

\subsubsection{Hyperparameter Analysis}
\begin{figure}[tb]
    \centering
    \includegraphics[width=0.87\linewidth]{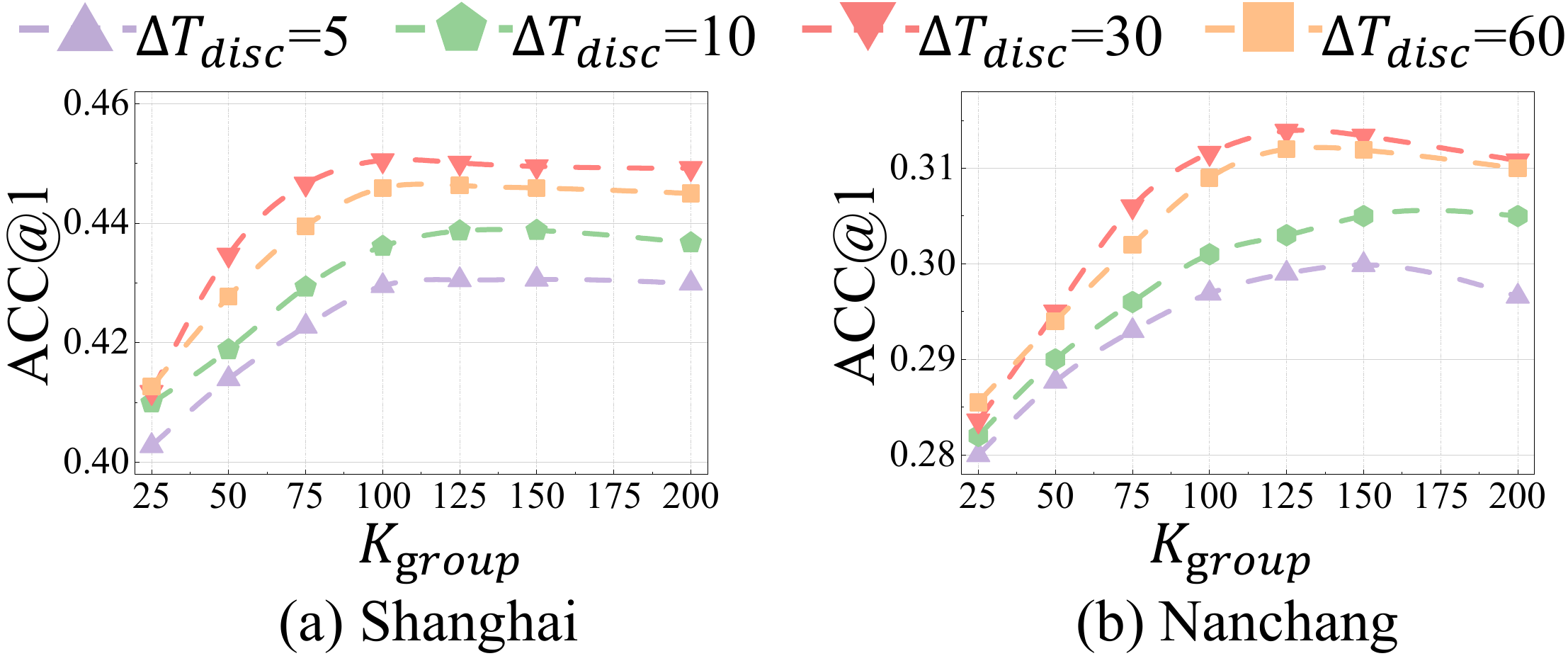}
    \caption{Sensitivity to the number of pattern groups $K_{\text{group}}$ and the temporal discretization window $\Delta T_{\text{disc}}$.}
    \label{fig:hyper_1}
\end{figure}

We further conduct hyperparameter analysis for the collective pattern builder. 
$K_{\text{group}}$ controls the number of behavior pattern groups, while $\Delta T_{\text{disc}}$ determines the temporal discretization granularity during generalization. As shown in Fig.~\ref{fig:hyper_1}, performance first improves and then saturates or slightly declines as these two parameters increase, indicating that overly coarse settings fail to distinguish behavioral patterns, whereas overly fine settings may fragment temporal regularities. Based on the results, we set $K_{\text{group}}=100$ and $\Delta T_{\text{disc}}=30$ minutes as the default configuration. 
Additional analyses of the number of sampled representative sequences $N_{\text{seq}}$, the center sampling ratio $R_{\text{center}}$, the memory size $M_{\text{size}}$, and the historical sequence length $T$ are provided in Appendix~\ref{app:hyperparameter_analysis}, where moderate settings consistently yield better performance.

\begin{figure}[tb]
    \centering
    \includegraphics[width=0.87\linewidth]{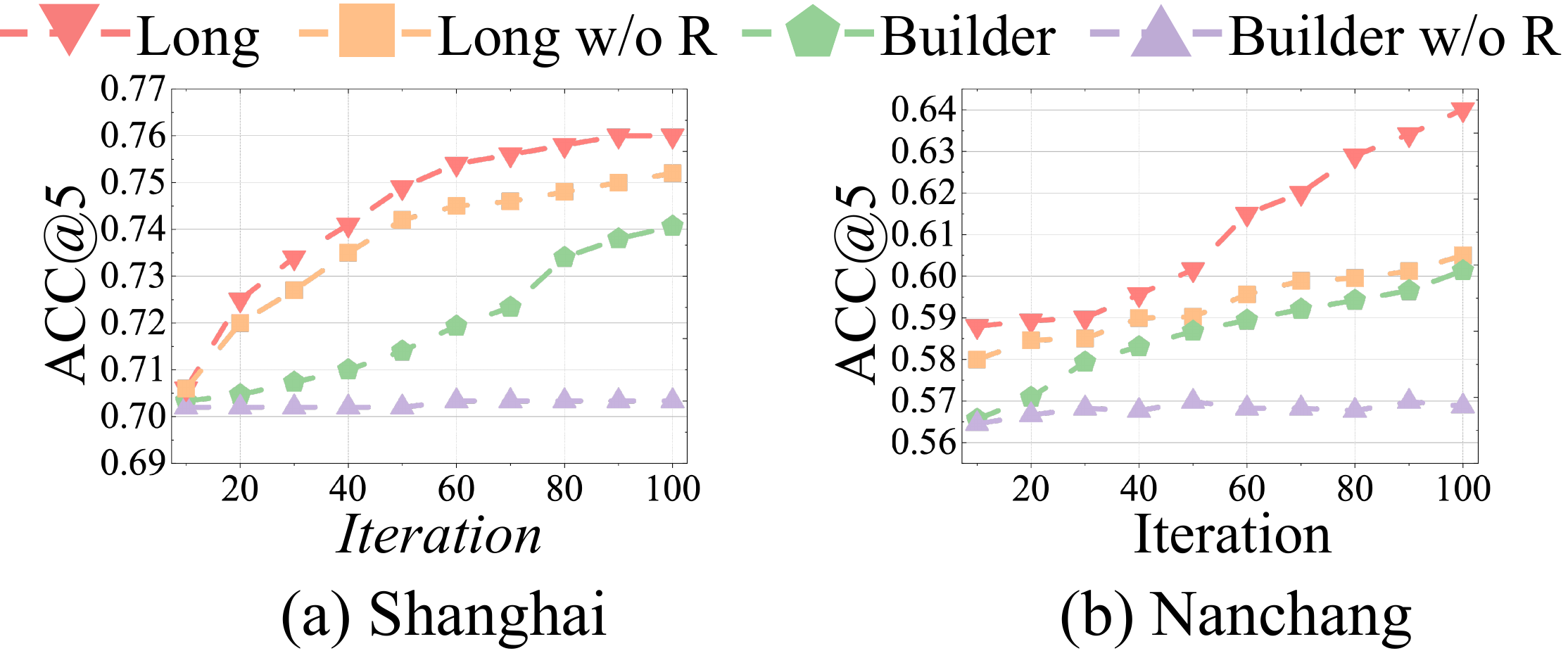}
    \caption{Effect of the reflection on the collective pattern builder and the long-term personalized pattern profiler.}
    \label{fig:reflection_1}
\end{figure}

\subsubsection{Reflection Effect Analysis}
\begin{figure}[tb]
    \centering
    \includegraphics[width=0.92\linewidth]{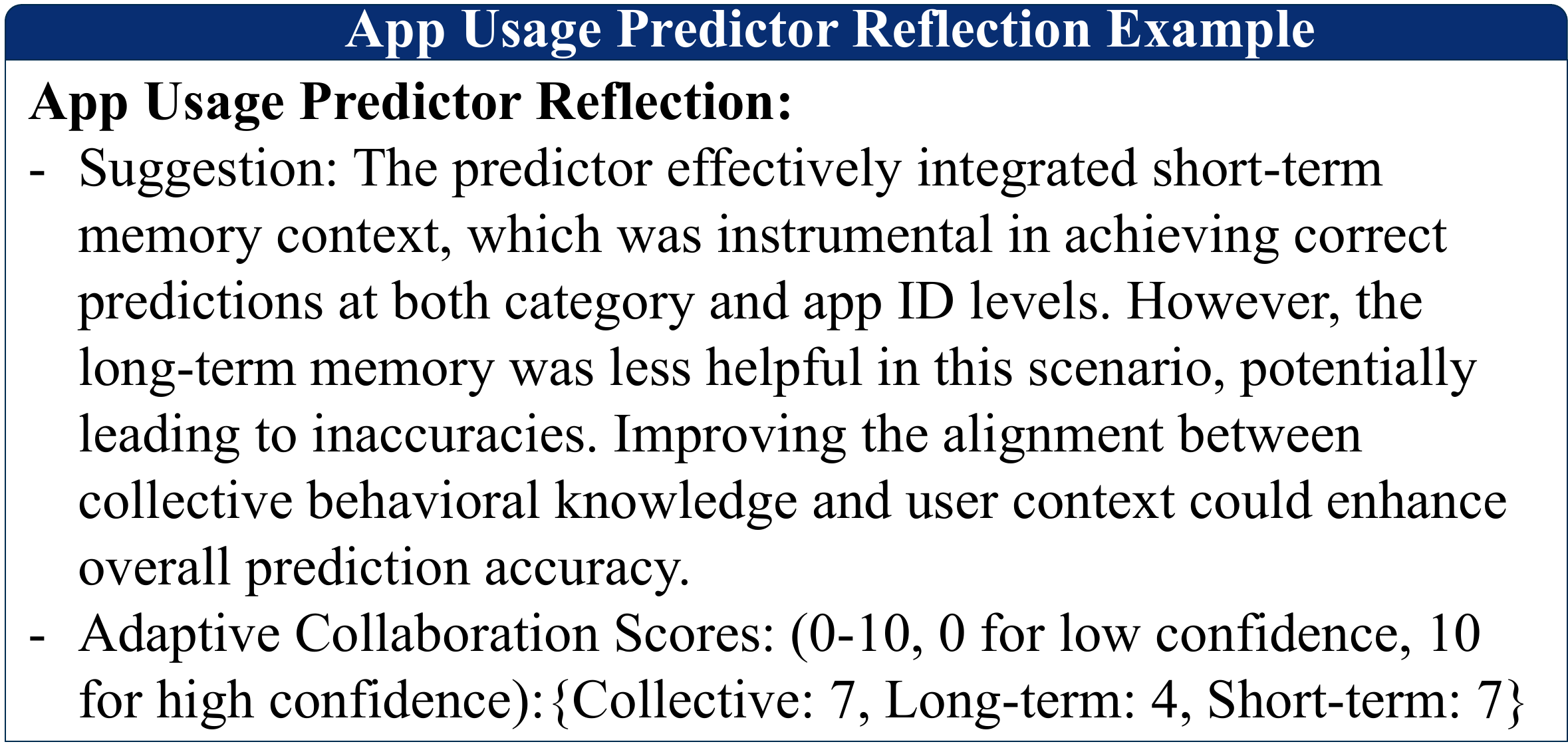}
    \caption{A reflection case on the app usage predictor.}
    \label{fig:reflection_case3}
\end{figure}

As shown in Fig.~\ref{fig:reflection_1}, reflection consistently improves performance over iterations, demonstrating its effectiveness in refining collective patterns, updating personalized memories, and calibrating contextual reliance.
A case in Fig.~\ref{fig:reflection_case3} illustrates how adaptive collaboration scores mitigate reliance on less informative contexts and improve agent coordination. 
Reflection yields greater improvements when contextual sources disagree, highlighting its effectiveness in resolving inter-agent conflicts (Appendix~\ref{app:re_analysis}).
A human-labeled analysis of failed predictions demonstrates the reflector's ability to distinguish informative evidence (Appendix~\ref{app:reflection_reliability}).
Collaboration scores exhibit stability and positive correlations with source-level predictive contributions (Appendix~\ref{app:score_reliability}).
Moreover, AgentApp exhibits low sensitivity to the reflection prompt (Appendix~\ref{app:reflection_prompts}).

\subsubsection{LLM Backbone}
We replace the default LLM with representative models while keeping the data, prompts, agent roles, and hyperparameters fixed.
As shown in Fig.~\ref{fig:backbone}, stronger backbones yield better performance on both datasets, with GPT-4o~\cite{hurst2024gpt} achieving the best overall results.
This highlights the importance of semantic reasoning in agent collaboration.
Detailed backbone comparisons and prompt sensitivity analyses are provided in Appendices~\ref{appen:llm_backbone} and~\ref{app:reflection_prompts}.

\begin{figure}[tb]
    \centering
    \includegraphics[width=0.92\linewidth]{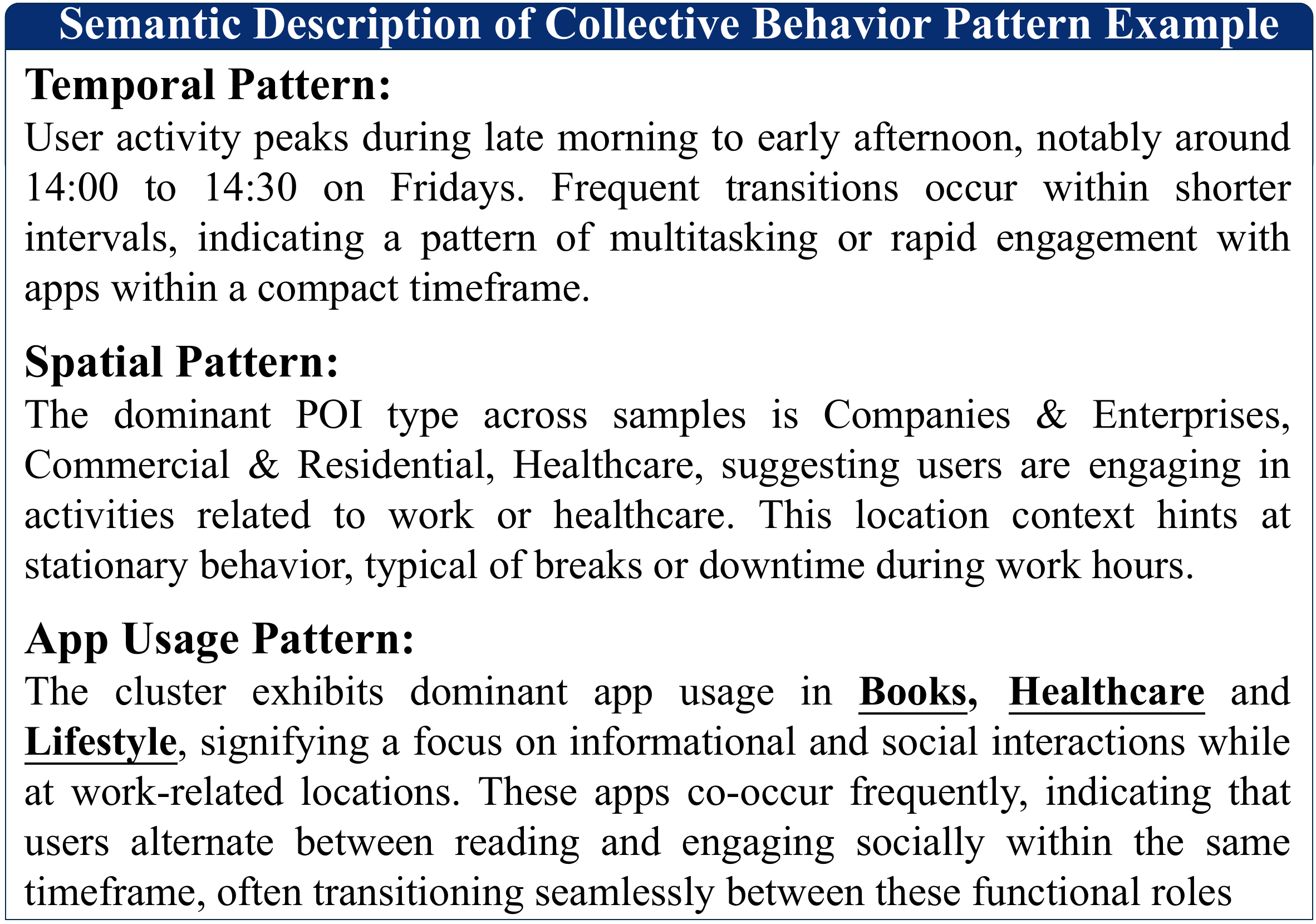}
    \caption{A behavior description example in Shanghai.}
    \label{fig:knowledge_sh_case2}
\end{figure}

\subsubsection{Collective Knowledge Analysis}
We analyze the characteristics of the behavioral pattern groups within the collective knowledge base $\mathcal{R}$.
As shown in Appendix~\ref{app:kb_analysis}, the behavioral pattern groups in both Shanghai and Nanchang exhibit long-tailed popularity distributions, indicating that the knowledge base captures not only prevalent behavioral routines but also diverse fine-grained usage patterns.
To further investigate the behavioral semantics of collective patterns, we present representative cases from Shanghai in Fig.~\ref{fig:knowledge_sh_case2} and Nanchang in Fig.~\ref{fig:knowledge_nc_case2} in Appendix~\ref{app:kb_analysis}.
Both cities exhibit context-dependent app usage patterns on Friday afternoons, yet differ in their peak activity periods and dominant app categories.
These observations demonstrate that the collective knowledge base captures shared behavioral regularities while preserving city-specific temporal characteristics.
Furthermore, Appendix~\ref{app:kb_analysis} shows that incorporating collective knowledge consistently improves the predictive performance of representative models, highlighting its reusability across different prediction frameworks.
Experiments in Appendix~\ref{appen:cross} further demonstrate its potential for large-scale deployment across diverse urban environments.

\subsection{Communication Overhead Analysis}
We evaluate inference latency, communication overhead, and token consumption per prediction and reflection on the Shanghai dataset. Input token consumption is measured based on user messages, excluding system prompts.
As shown in Table~\ref{tab:overhead_cost}, reflection accounts for most of the latency due to additional reasoning, knowledge base updates, and personalized memory refinement.
Reducing reflection frequency can mitigate these costs while maintaining competitive performance (Appendix~\ref{app:overhead}), while hardware and system optimization may further improve efficiency.
Moreover, under identical contexts and reasoning rounds, AgentApp reduces the reported token consumption by 17.61\% while improving ACC@1 by 12.24\% compared with the single-agent variant (Appendix~\ref{app:cost_comparison}).

\begin{table}[tb]
    \centering
    \resizebox{0.88\columnwidth}{!}{
    \begin{tabular}{c|cccc}
    \toprule
    Cost & \makecell{inference \\ latency} & \makecell{communication \\ overhead} & \makecell{input token \\ consumption} & \makecell{output token \\ consumption} \\
    \midrule
    prediction & $2.12_{\pm 0.60}$s & $0.32_{\pm 0.12}$s & $342.76_{\pm 51.09}$  & $157.48_{\pm 15.01}$ \\
    reflection & $5.20_{\pm 1.03}$s & $0.96_{\pm 0.14}$s & $623.22_{\pm 71.86}$  & $249.01_{\pm 15.13}$ \\
    total      & $7.32_{\pm 1.44}$s & $1.28_{\pm 0.26}$s & $965.98_{\pm 102.17}$ & $406.49_{\pm 28.14}$ \\
    \bottomrule
    \end{tabular}
    }
\caption{Average cost per app prediction and reflection on the Shanghai dataset.}
\label{tab:overhead_cost}
\end{table}

%% file: app.tex
\raggedbottom
\setlength{\textfloatsep}{10pt plus 2pt minus 2pt}
\setlength{\floatsep}{8pt plus 2pt minus 2pt}
\setlength{\intextsep}{10pt plus 2pt minus 2pt}
\setlength{\dbltextfloatsep}{12pt plus 2pt minus 2pt}
\setlength{\dblfloatsep}{10pt plus 2pt minus 2pt}
\captionsetup[figure]{skip=4pt}
\captionsetup[table]{skip=4pt}
\renewcommand{\topfraction}{0.9}
\renewcommand{\bottomfraction}{0.8}
\renewcommand{\textfraction}{0.1}
\renewcommand{\floatpagefraction}{0.8}
\renewcommand{\dbltopfraction}{0.9}
\renewcommand{\dblfloatpagefraction}{0.8}

\section{Details of Datasets}
\label{app:datasets}
The Shanghai dataset was collected by an internet service provider over one week in April 2016 and includes the entire metropolitan region of Shanghai, one of the largest cities in the world. 
The Nanchang dataset was gathered by one of the largest network operators in China between May 19 and 25, 2022, spanning the whole metropolitan area of Nanchang, a provincial capital in China.
Both datasets contain fine-grained app usage records, with each entry including a location, timestamp, and app ID. 
Table~\ref{tab:Dataset} summarizes the statistics of the two real-world datasets.
During preprocessing, we remove records with invalid app or location IDs and retain only the first usage event of the same app by the same user within a five-minute window.

\begin{table*}[!t]
\centering
\footnotesize
\resizebox{0.98\linewidth}{!}{
\begin{tabular}{c|ccccccc}
\toprule
Cities & Collection Date & \# Users & \# Apps & \# Records & \makecell{\# App \\ Categories} & \# Location & \makecell{Avg. Records \\ per User}\\
\midrule
Shanghai & \text{19 April 2016 -- 26 April 2016} & 870  & 305 & $2,518,108$ & 20 & $12,576$ & $2,894$ \\
Nanchang & \text{19 May 2022 -- 25 May 2022}     & 9,466 & 640 & $20,556,868$ & 22 & $63,200$ & $2,171$ \\
\bottomrule
\end{tabular}
}
\caption{Dataset Statistics.}
\label{tab:Dataset}
\end{table*}

\section{Details of Baselines}
\label{app:baselines}

$\bullet$ \textbf{AppUsage2Vec}~\cite{zhao2019appusage2vec}: A deep learning (DL) model for temporal mobile app usage prediction; it leverages users' app usage sequences and employs vector representations to characterize relationships between users, apps, and sequences.

$\bullet$ \textbf{CoSEM}~\cite{khaokaew2021cosem}: A DL-based app usage prediction method; it integrates users' historical app usage records and their usage intentions to enable comprehensive feature modeling for more accurate predictions.

$\bullet$ \textbf{CADHG}~\cite{huang2025predicting}: A context-aware dynamic hypergraph model for mobile app usage prediction. It takes spatiotemporal information and historical app usage sessions as inputs, and models intra-session hyper-relations via dynamic hypergraphs.

$\bullet$ \textbf{IntentApp}~\cite{shen2026intentapp}: A multi-granularity intent-aware app usage prediction model. It learns contextual intent representations from a heterogeneous session graph and combines intents through a hierarchical repeat--explore fusion network to predict the next app.

$\bullet$ \textbf{SMAUG}~\cite{huang2025smaug}: A semantically enhanced conditional diffusion model combining DL and LLMs. It processes spatiotemporal data and user mobility trajectories, integrating a hierarchical generation framework and LLM-based semantic enhancement to generate mobile app usage data.

$\bullet$ \textbf{MAPLE}~\cite{khaokaew2024maple}: A two-stage application prediction model based on large language models. It transforms heterogeneous contexts through templates and predicts application categories and specific applications to model the relevance between users and applications.

$\bullet$ \textbf{PIGEON}~\cite{lan2025open}: This method combines GNNs and LLMs for open-set living-need prediction, refining LLM outputs with Maslow's framework and using an open-set recall module to map needs to services.

\section{Details of Metrics}
\label{app:metrics}
We compare the predicted top-$K$ list with the ground truth to evaluate the app-prediction performance of our model, and we employ three commonly used evaluation metrics: $ACC@K$, $MRR@K$, and $NDCG@K$. We report these metrics for both app prediction and app category prediction. Each prediction has one ground-truth label, and dataset-level scores are averaged over test predictions.

\textbf{Accuracy ($\mathbf{ACC@K}$)} measures the proportion of test samples whose ground-truth app appears in the top-$K$ predicted list. It is defined as:
\begin{equation}
    ACC@K = \frac{\# hit@K}{N_{\mathrm{test}}},
\end{equation}
where $\# hit@K$ is the number of correct top-$K$ predictions and $N_{\mathrm{test}}$ is the number of test predictions.

\textbf{Mean Reciprocal Rank ($\mathbf{MRR@K}$)} assigns higher scores to correct apps at higher ranks:
\begin{equation}
    MRR@K = \frac{1}{N_{\mathrm{test}}} \sum_{i=1}^{N_{\mathrm{test}}}rank_i,
\end{equation}
where $rank_i$ is the reciprocal rank of the correct app for prediction $i$, or zero if it is outside the top-$K$ list.

\textbf{Normalized Discounted Cumulative Gain ($\mathbf{NDCG@K}$)} discounts lower-ranked relevant apps and normalizes the result by the ideal ranking: 
\begin{equation}
NDCG@K=
\frac{
\sum_{i=1}^{K} \frac{2^{rel_i}-1}{\log_2(i+1)}
}{
\sum_{j=1}^{|REL_K|} \frac{2^{rel_j^\star}-1}{\log_2(j+1)}
}.
\end{equation}
Here, $rel_i$ denotes binary relevance at rank $i$, and $rel_j^\star$ denotes relevance in the ideal ranking $REL_K$. With one correct app, the ideal gain is 1. 

\section{Details of Implementation}
\label{app:implementation}
In this paper, we split the datasets into training and testing sets based on date. For all users, app usage records from the first five days are used for 
training, while those from the remaining days are used for testing, ensuring no temporal overlap between the two sets.
We set the observation length to $12$ and the prediction length to $1$.
The number of collective behavior groups $K_{\text{group}}$ is set to $100$, the center ratio $R_{\text{center}}$ is set to $0.8$, and we set $N_{\text{seq}}$ to $5$ samples for semantic description generation of each behavior group.
The memory size $M_{\text{size}}$ of long-term memory for each spatiotemporal condition is set to $5$.
Non-LLM baselines receive RAG-retrieved collective-pattern embeddings under the same training protocol.
LLM baselines use GPT-4o without fine-tuning and receive updated collective information and personalized memories as feedback, but no reflection-driven adaptive collaboration.
All methods receive ground-truth labels only after prediction.
We report means and standard deviations over five runs and use a paired bootstrap test to assess significance.
Single-agent receives the same contexts as AgentApp, with comparable token budgets. Rule-weighting retains semantic feedback and initializes the collaboration scores to (7, 6, 7). Instead of LLM-based score adjustment, each source's score increases by one for a correct prediction and decreases by one otherwise, bounded within (0, 10). Det-Collective represents collective behavioral knowledge using a fixed population-level app preference transition matrix rather than dynamically maintained semantic descriptions generated by the LLM.
We use GPT-4o as the default LLM backbone with the temperature set to $0.8$, and use OpenAI \texttt{text-embedding-3-large} as the LLM encoder. Experiments are run from a workstation with a single NVIDIA GeForce RTX 4090 GPU. The source code and datasets are available at \url{https://anonymous.4open.science/r/AgentApp-8202}.

\paragraph{Online Evaluation Protocol.}
Algorithm~\ref{alg:online_evaluation} processes test events chronologically, revealing ground truth only after prediction. All updates affect subsequent predictions only.

\begin{algorithm}[!htbp]
    \caption{Online evaluation protocol.}
    \label{alg:online_evaluation}
    \small
    \begin{algorithmic}[1]
        \Require First five days of data; test events
        \State Initialize $\mathcal{R}$ and personalized memories from the first five days
        \For{each test event $(u,T)$ in chronological order}
            \State Retrieve $C_{\mathrm{col}}$ and $C_{\mathrm{per}}$ using only knowledge and memories available before $T$
            \State $C_{\mathrm{app}} \gets \Call{PredictTopK}{C_{\mathrm{col}}, C_{\mathrm{per}}, R_{\mathrm{app}}^{T-1}}$
            \State Observe the ground-truth app $a_T^u$
            \State $(R_{\mathrm{col}}^T, R_{\mathrm{per}}^T, R_{\mathrm{app}}^T) \gets$
            \Statex \hspace{\algorithmicindent}\Call{Reflect}{$C_{\mathrm{col}}, C_{\mathrm{per}}, C_{\mathrm{app}}, a_T^u$}
            \State Update local memories using $a_T^u$ and $R_{\mathrm{per}}^T$
            \State Store $R_{\mathrm{app}}^T$ for subsequent predictions
            \If{global synchronization occurs}
                \State Refine $\mathcal{R}$ using available $R_{\mathrm{col}}$ signals
            \EndIf
        \EndFor
    \end{algorithmic}
\end{algorithm}

\section{Privacy Protection and Leakage Assessment}
\label{app:privacy}

\paragraph{Privacy Protection.}
All data were de-identified before being made available to us.
To further mitigate privacy risks, AgentApp generalizes app
identities into app categories, locations into POI types, and
timestamps into 30-min intervals. Collective pattern
descriptions are then generated at the group level from these
generalized records, reducing the exposure of fine-grained
individual behaviors.

\paragraph{Privacy Leakage Assessment.}
To assess potential privacy leakage, we conduct membership
inference attacks (MIAs) on both generalized behavioral records
and semantic descriptions. We adopt ROC-AUC as the evaluation
metric, where a value close to 0.5 indicates attack performance
close to random guessing.

\begin{table}[htbp]
    \centering
    \small
    \begin{tabular}{lcc}
        \toprule
        Dataset & Generalized & Semantic \\
        \midrule
        Shanghai & $0.543_{\pm 0.032}$ & $0.525_{\pm 0.009}$ \\
        Nanchang & $0.528_{\pm 0.029}$ & $0.539_{\pm 0.011}$ \\
        \bottomrule
    \end{tabular}
    \caption{Membership inference attack results (AUC).}
    \label{tab:privacy}
\end{table}

As shown in Table~\ref{tab:privacy}, all AUC values are close
to the random-guessing baseline (0.5), suggesting limited
membership leakage under the evaluated attack. However,
these empirical results do not constitute formal privacy
guarantees such as differential privacy or $k$-anonymity.

\section{Hyperparameter Analysis}
\label{app:hyperparameter_analysis}

\begin{figure}[!htbp]
    \centering
    \includegraphics[width=\linewidth]{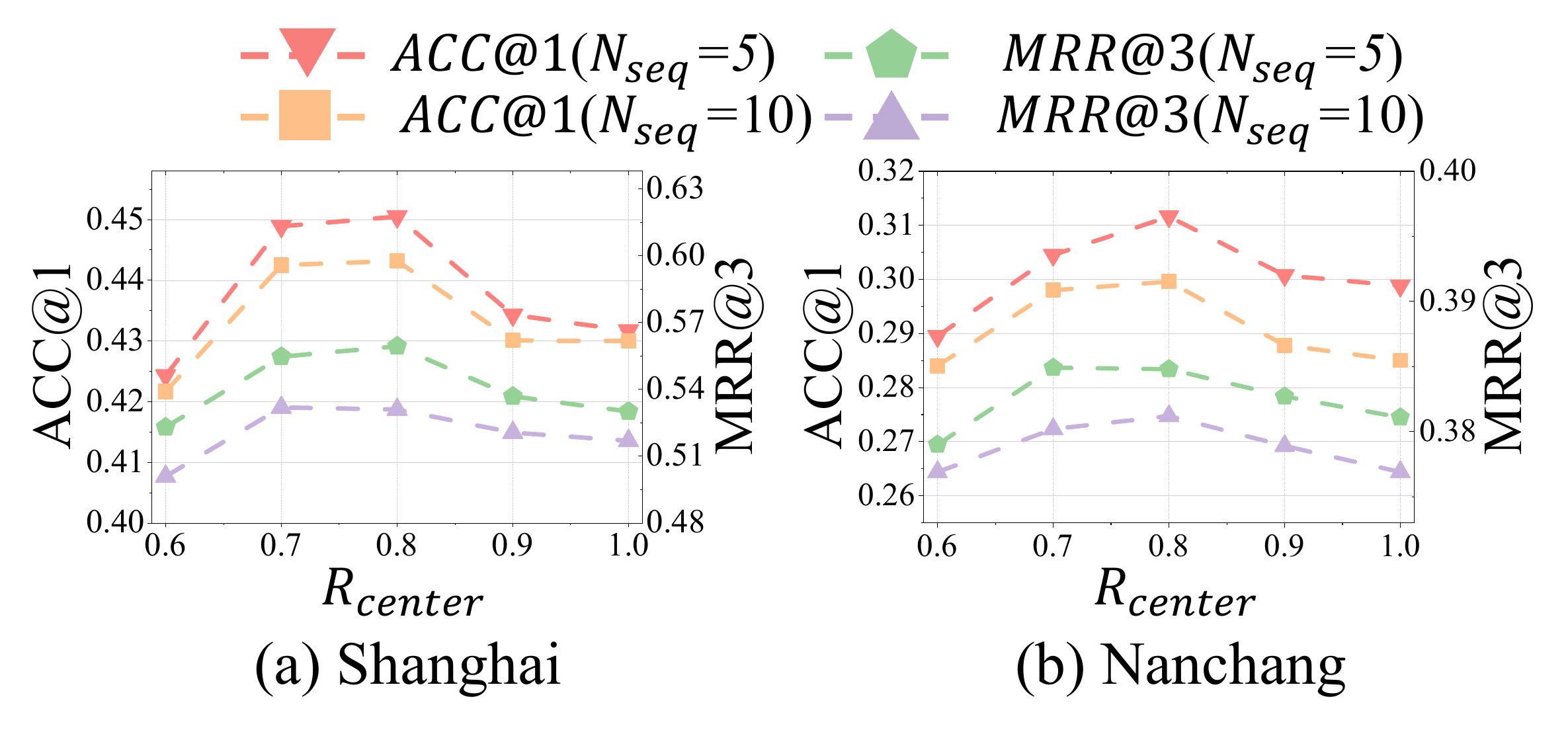}
    \caption{Sensitivity of AgentApp to the number of representative app usage behaviors $N_{\text{seq}}$ in each pattern group and the center ratio $R_{\text{center}}$ on the Shanghai and Nanchang datasets.}
    \label{fig:hyper_2}
\end{figure}

We further analyze how the key hyperparameters of the collective pattern builder and the personalized pattern profiler affect the prediction performance of AgentApp.
As for the collective pattern builder, $N_{\text{seq}}$ specifies the number of sampled behaviors used for semantic description of the group, and $R_{\text{center}}$ controls the proportion of behaviors near the cluster center.
These two hyperparameters balance representativeness and diversity within collective behavior patterns.
As illustrated in Fig.~\ref{fig:hyper_2}, performance peaks at moderate settings since insufficient samples produce incomplete descriptions, whereas excessive peripheral samples introduce noise, and we set $N_{\text{seq}} = 5$ and $R_{\text{center}} = 0.8$ accordingly.

\begin{figure}[!htbp]
    \centering
    \includegraphics[width=\linewidth]{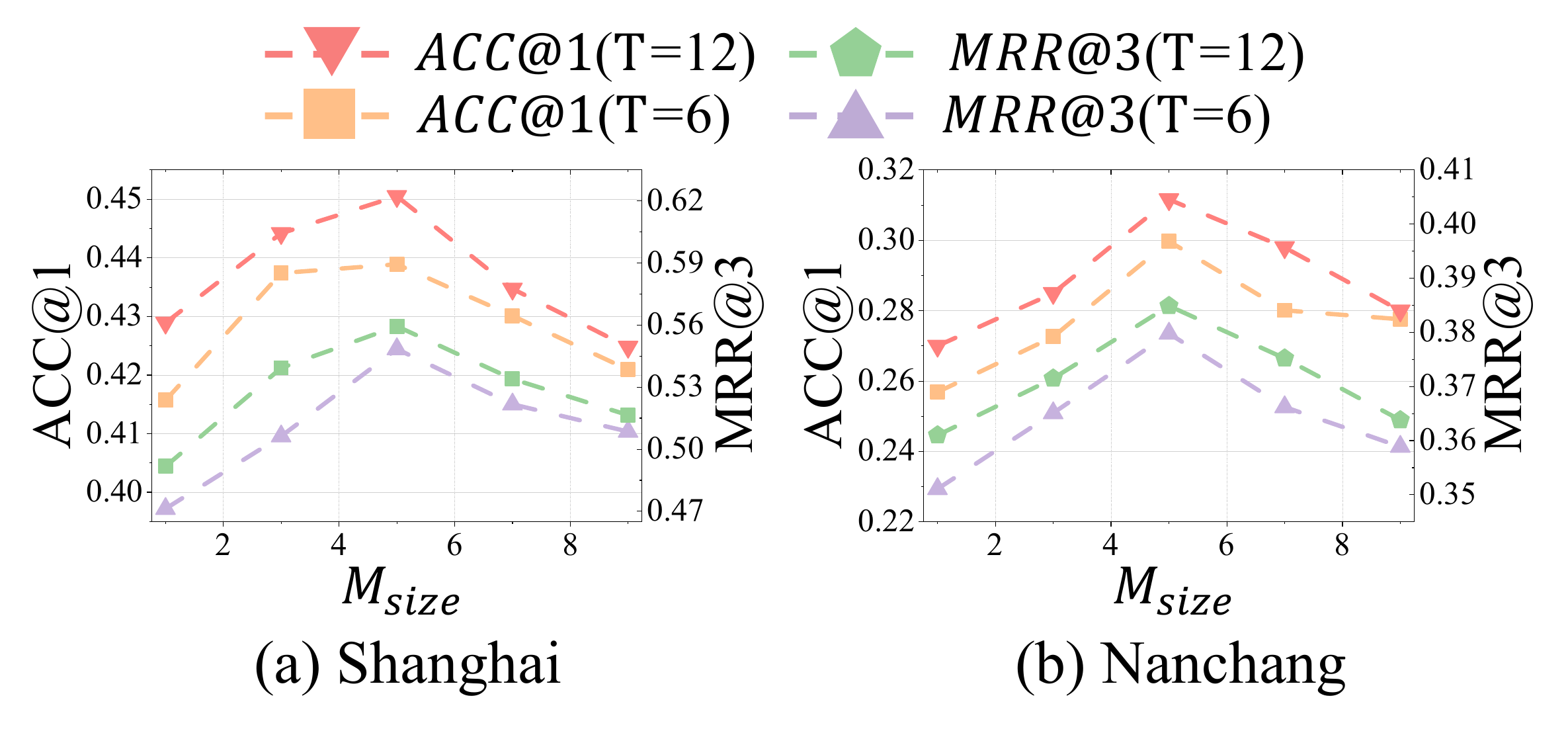}
    \caption{Sensitivity of AgentApp to the long-term memory size $M_{\text{size}}$ and the short-term observed app usage behavior length $T$ on the Shanghai and Nanchang datasets.}
    \label{fig:hyper_3}
\end{figure}

As for the personalized pattern profiler, $M_{\text{size}}$ specifies the number of high-frequency apps and categories retained in long-term memory, while $T$ denotes the length of recent app usage history encoded in short-term memory.
These two hyperparameters jointly control the amount of personalized pattern information provided to the predictor.
As shown in Fig.~\ref{fig:hyper_3}, increasing $M_{\text{size}}$ and $T$ initially improves performance, followed by degradation.
We therefore adopt moderate settings and fix $M_{\text{size}} = 5$ and $T = 12$, capturing both comprehensive personalized habits and dynamic user intent, thereby achieving a balance between informativeness and robustness.

\section{Impact of LLM Backbone}
\label{appen:llm_backbone}
We conduct experiments to evaluate the impact of LLM backbone choice on the performance of AgentApp. 
Specifically, we replace the default backbone with several representative LLMs, including GPT-4o, GPT-4o-mini~\cite{hurst2024gpt}, Gemini-2.5, Gemini-2.0~\cite{comanici2025gemini}, DeepSeek-R1~\cite{guo2025deepseek}, and DeepSeek-Chat~\cite{liu2024deepseek}, while keeping all other components and hyperparameters unchanged.
Each backbone is used consistently across all four agents to ensure a fair comparison.

\begin{figure}[!htbp]
    \centering
    \includegraphics[width=\linewidth]{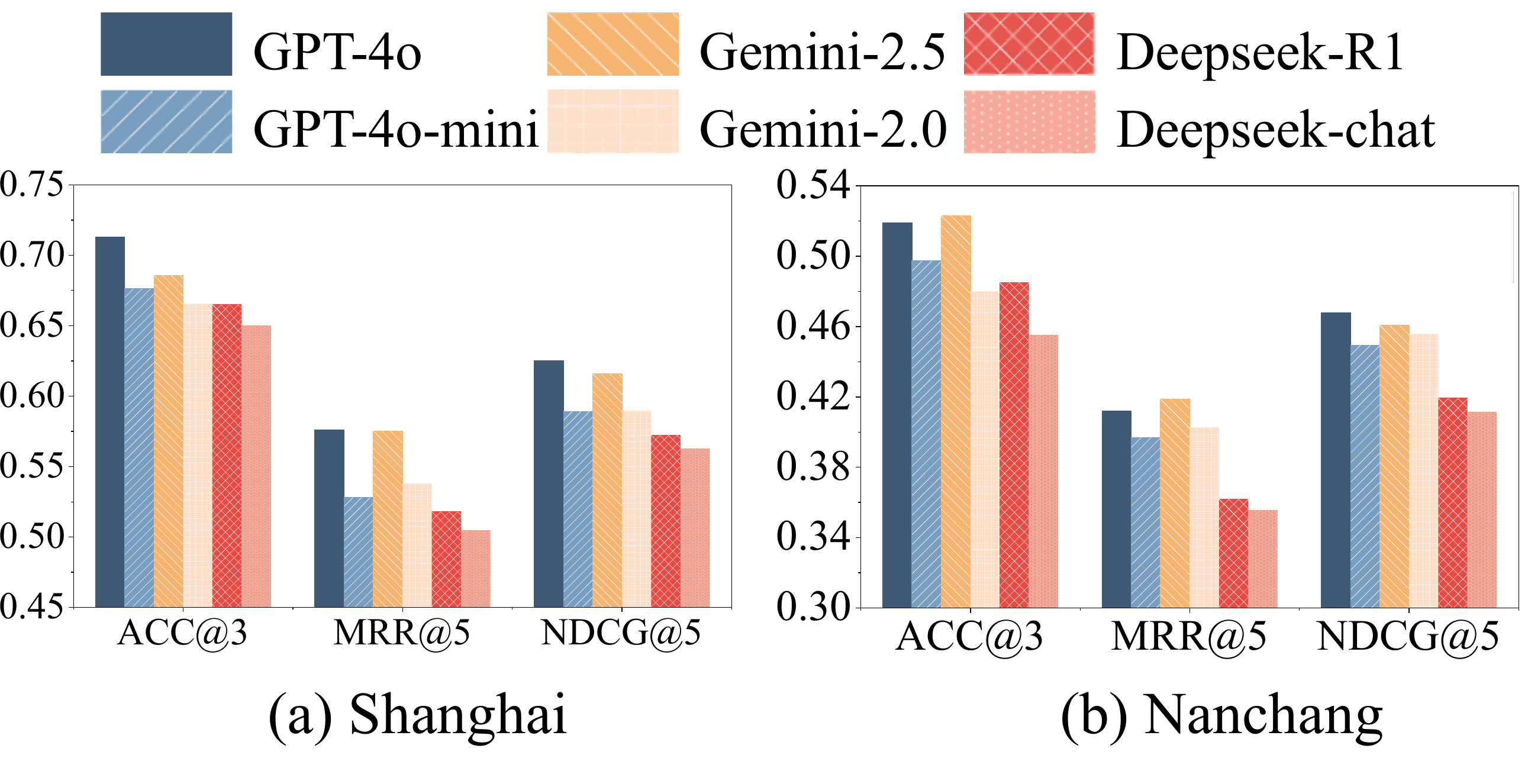}
    \caption{Comparison of performance with different LLM backbones on the Shanghai and Nanchang datasets.}
    \label{fig:backbone}
\end{figure}
As shown in Fig.~\ref{fig:backbone}, the overall performance is strongly correlated with the reasoning and semantic comprehension capabilities of the underlying LLM.
Among all evaluated models, GPT-4o achieves the best results on both datasets, highlighting its superior ability to interpret complex app usage contexts and support multi-agent reasoning in AgentApp.
In contrast, lightweight or earlier-generation models such as GPT-4o-mini and Gemini-2.0 show noticeable performance degradation, particularly on NDCG@5, indicating limited capacity in fine-grained ranking and contextual reasoning.
DeepSeek-R1 and DeepSeek-Chat achieve competitive results but remain inferior to GPT-4o across most metrics.

\subsection{MAPLE Backbone Alignment}
\label{app:maple_backbone}
To assess backbone alignment for MAPLE, we conduct a separate experiment on Shanghai, comparing its original fine-tuned T5-small backbone with GPT-4o without fine-tuning.
As shown in Table~\ref{tab:maple_backbone}, GPT-4o achieves higher ACC@1, ACC@3, and MRR@5 than T5-small in this comparison.

\begin{table}[!htbp]
    \centering
    \small
    \begin{tabular}{lrrr}
        \toprule
        Backbone & ACC@1 & ACC@3 & MRR@5 \\
        \midrule
        T5-small & 0.4097 & 0.6379 & 0.5048 \\
        GPT-4o & \textbf{0.4103} & \textbf{0.6465} & \textbf{0.5098} \\
        \bottomrule
    \end{tabular}
    \caption{MAPLE backbone comparison on Shanghai: original fine-tuned T5-small versus GPT-4o without fine-tuning.}
    \label{tab:maple_backbone}
\end{table}

\section{Cross-city Analysis}
\label{appen:cross}
\begin{figure}[!htbp]
    \centering
    \begin{minipage}{0.49\linewidth}
        \centering
        \includegraphics[width=\linewidth]{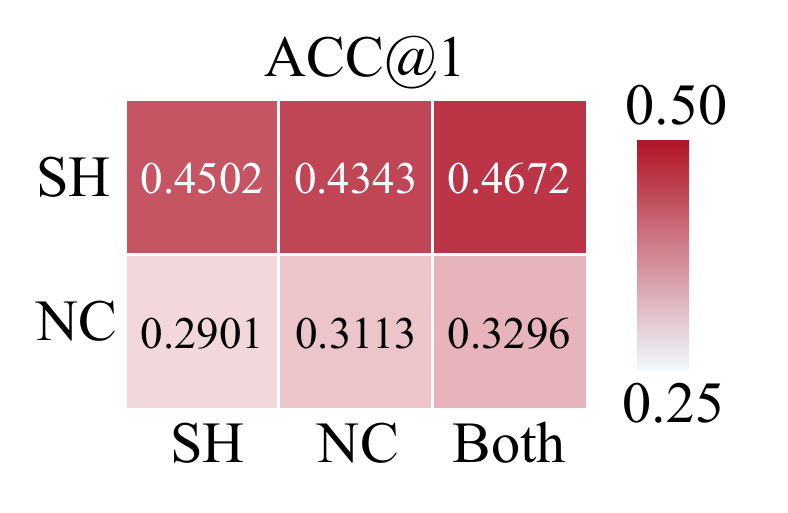}
    \end{minipage}
    \hfill
    \begin{minipage}{0.49\linewidth}
        \centering
        \includegraphics[width=\linewidth]{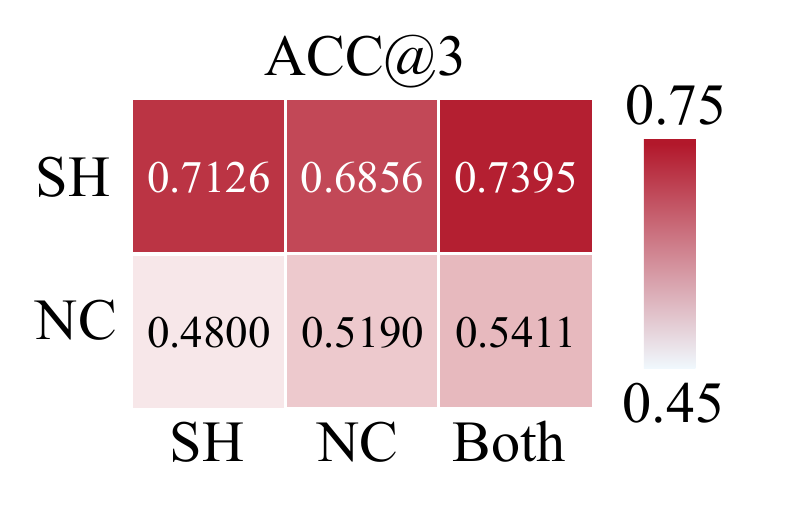}
    \end{minipage}
    \begin{minipage}{0.49\linewidth}
        \centering
        \includegraphics[width=\linewidth]{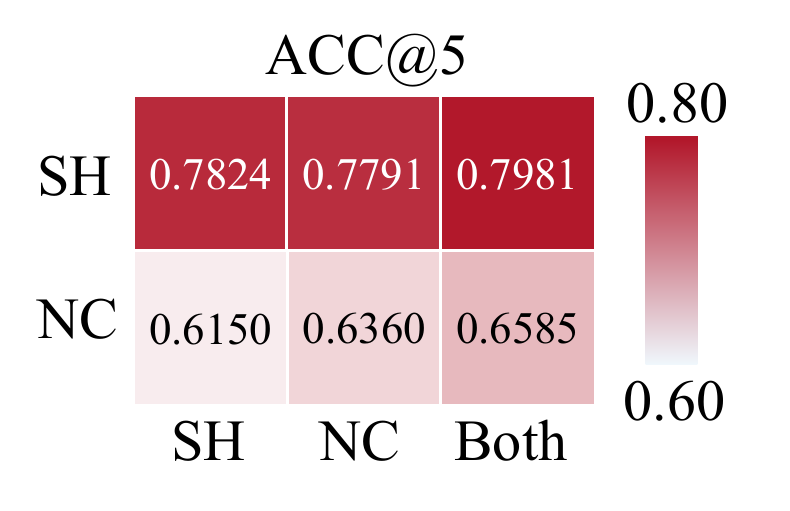}
    \end{minipage}
    \hfill
    \begin{minipage}{0.49\linewidth}
        \centering
        \includegraphics[width=\linewidth]{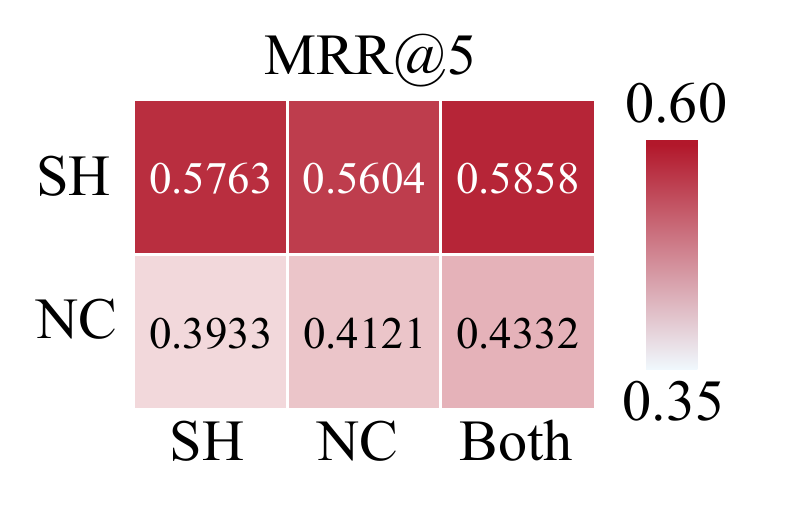}
    \end{minipage}
    \caption{Generalization performance of AgentApp when transferring across cities. The horizontal axis denotes source cities and the vertical axis denotes target cities, where `SH' and `NC' denote Shanghai and Nanchang, respectively. `Both' represents a joint knowledge base built from users in both cities.}
    \label{fig:generalization}
\end{figure}

We conduct a cross-city analysis to evaluate the transferability of the collective knowledge base $\mathcal{R}$. The first five days of target-city data are used to initialize personalized memories and refine the transferred knowledge base. As shown in Fig.~\ref{fig:generalization}, which compares performance across different source-target city combinations, AgentApp maintains consistently strong results even when the knowledge base is applied to an unseen city. This indicates that $\mathcal{R}$ effectively captures and reuses underlying behavioral regularities that transcend geographic boundaries. Furthermore, performance improves when utilizing a joint knowledge base constructed from both cities. This gain highlights the scalability and robustness of our approach, suggesting that larger, more diverse datasets enhance the model's predictive power. These findings underscore AgentApp's potential for large-scale real-world deployment across diverse urban environments.

\section{Collective Knowledge Analysis}
\label{app:kb_analysis}

\begin{figure}[!htbp]
    \centering
    \includegraphics[width=0.95\linewidth]{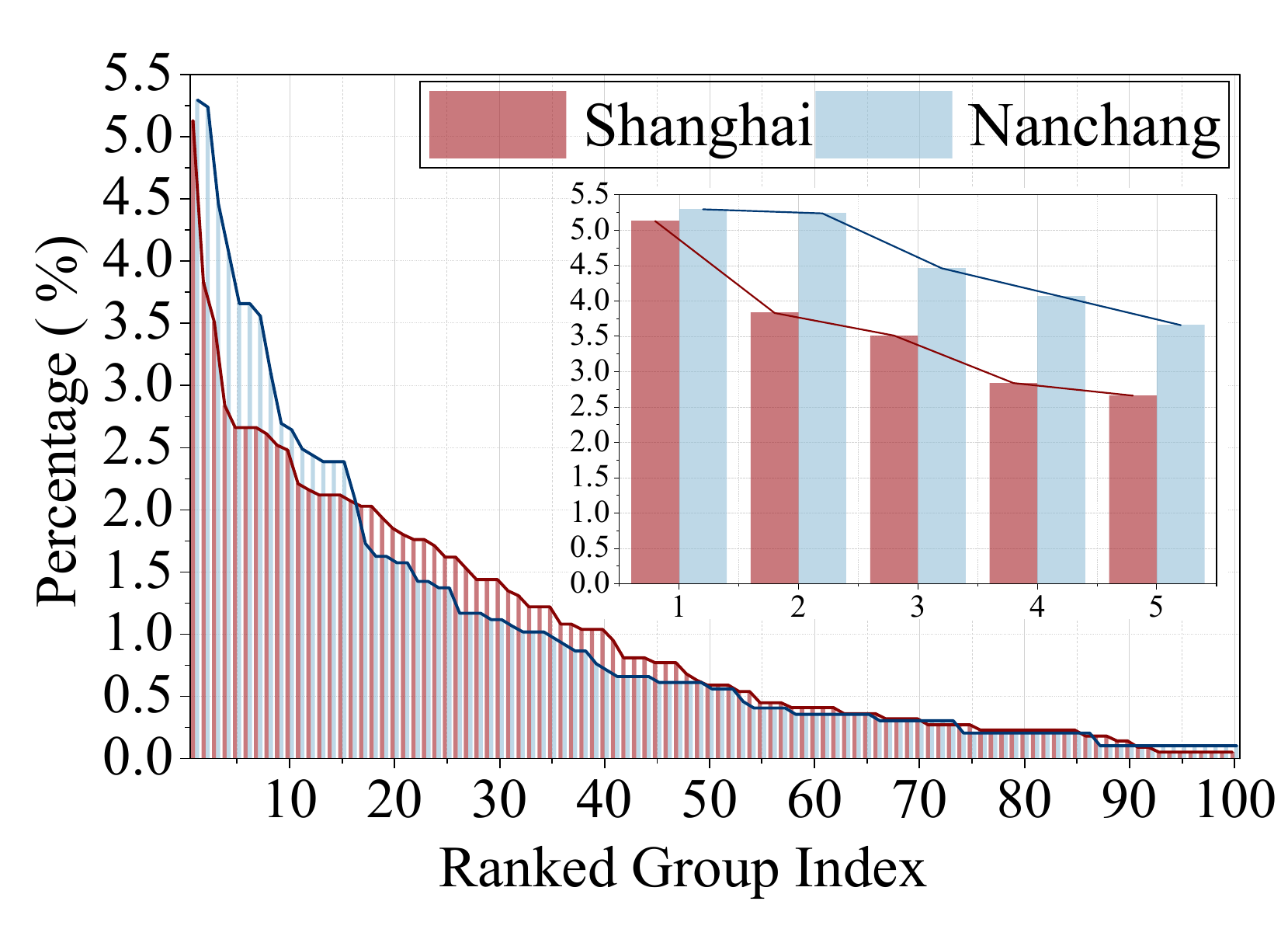}
    \caption{Distribution of retrieval frequencies of pattern groups in the knowledge base.}
    \label{fig:group_distribution}
\end{figure}

We count the number of times each group is selected by the collective pattern builder and derive the corresponding popularity distribution.
Fig.~\ref{fig:group_distribution} presents the popularity distributions for Shanghai and Nanchang, where groups are ranked by popularity on the horizontal axis and the vertical axis reports the corresponding percentage.
The inset zooms in on the top-ranked groups to highlight the head of the distribution.
As shown in the figure, both cities exhibit long-tailed popularity distributions, indicating that app usage behaviors are effectively summarized by a limited set of groups, together with a long tail capturing more diverse behaviors.

\begin{figure}[!htbp]
    \centering
    \includegraphics[width=0.95\linewidth]{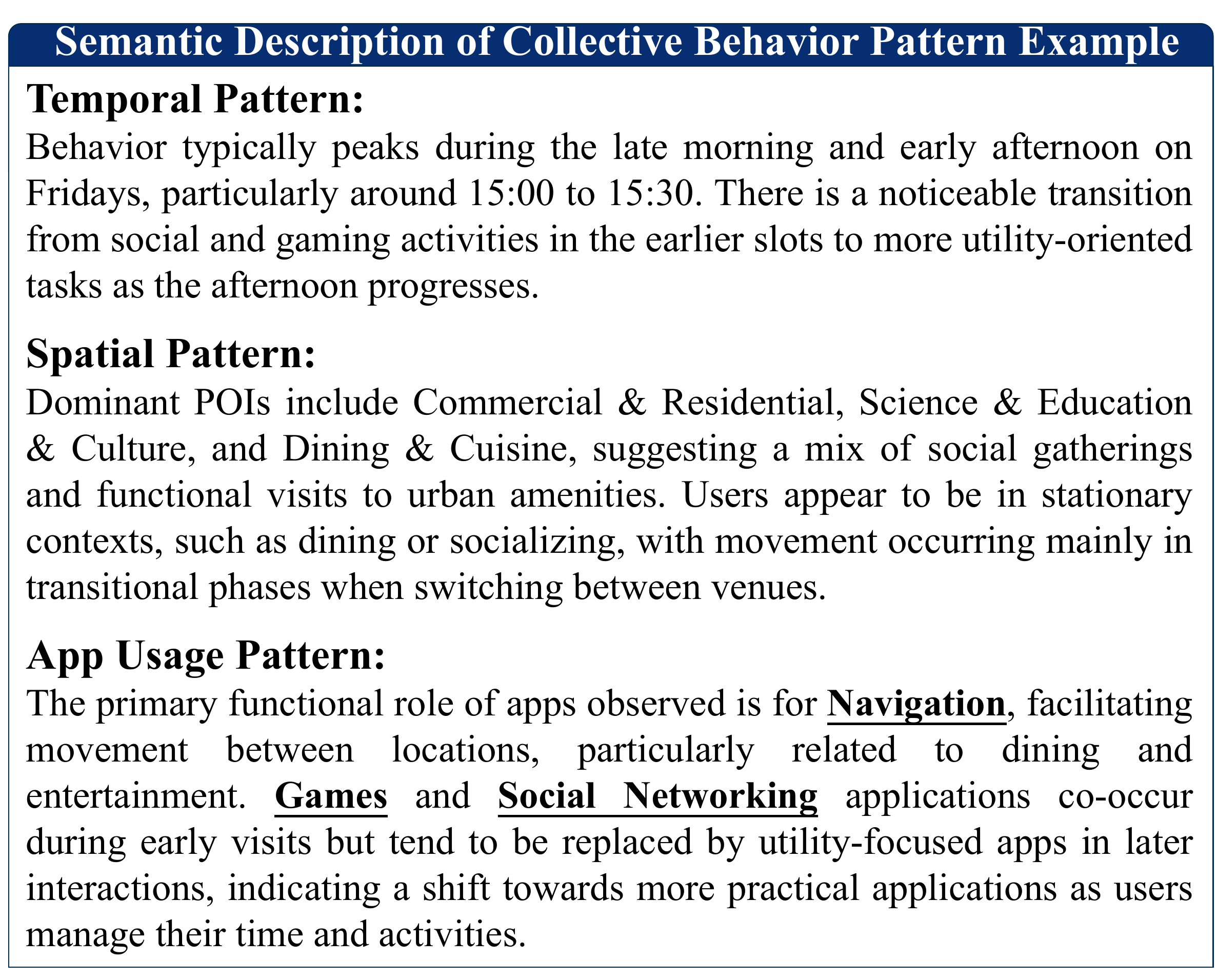}
    \caption{An example semantic description of a popular behavior group in Nanchang.}
    \label{fig:knowledge_nc_case2}
\end{figure}

\begin{table}[!htbp]
    \centering
       \footnotesize
    \resizebox{\columnwidth}{!}{
    \begin{tabular}{c|c|cccc}
    \toprule
    Dataset & Methods & ACC@1 & ACC@3 & MRR@3 & NDCG@3 \\
    \midrule
    \multirow{6}{*}{Shanghai}
    & LSTM              & 0.2700 & 0.4300 & 0.3442 & 0.3664 \\
    & LSTM-R          & 0.3350 & 0.5850 & 0.4425 & 0.4790 \\
    & \cellcolor{gray!20}\emph{Improvement} \%         & \cellcolor{gray!20}+24.07 & \cellcolor{gray!20}+36.05 & \cellcolor{gray!20}+28.56 & \cellcolor{gray!20}+30.73 \\
    \cmidrule(lr){2-6}
    & AppUsage2Vec      & 0.3243 & 0.4856 & 0.4048 & 0.4259 \\
    & AppUsage2Vec-R      & 0.3479 & 0.5556 & 0.4427 & 0.4718 \\
    & \cellcolor{gray!20}\emph{Improvement} \%         & \cellcolor{gray!20}+7.28 & \cellcolor{gray!20}+14.42 & \cellcolor{gray!20}+9.36 & \cellcolor{gray!20}+10.78 \\
    \midrule
    \multirow{6}{*}{Nanchang}
    & LSTM              & 0.1200 & 0.2800 & 0.1977 & 0.2191 \\
    & LSTM-R          & 0.1400 & 0.3500 & 0.2450 & 0.2725 \\
    & \cellcolor{gray!20}\emph{Improvement} \%         & \cellcolor{gray!20}+16.67 & \cellcolor{gray!20}+25.00 & \cellcolor{gray!20}+23.93 & \cellcolor{gray!20}+24.37 \\
    \cmidrule(lr){2-6}
    & AppUsage2Vec      & 0.2161 & 0.3670 & 0.2779 & 0.3006 \\
    & AppUsage2Vec-R      & 0.2303 & 0.4022 & 0.3097 & 0.3336 \\
    & \cellcolor{gray!20}\emph{Improvement} \%         & \cellcolor{gray!20}+6.57 & \cellcolor{gray!20}+9.59  & \cellcolor{gray!20}+11.44 & \cellcolor{gray!20}+10.98  \\
    \bottomrule
    \end{tabular}
    }
\caption{Effect of knowledge base augmentation on different backbones. ``-R'' denotes models augmented with the knowledge base $\mathcal{R}$.}
\label{tab:kb}
\end{table}

Despite this shared structural foundation, the popularity distributions differ between the two cities. Nanchang exhibits a more concentrated head, where top-ranked groups exert greater dominance; conversely, Shanghai exhibits greater behavioral diversity, particularly among medium-frequency patterns. These discrepancies are likely rooted in city-specific socio-spatial dynamics. Shanghai’s heterogeneous population structure and multifaceted service ecosystem cultivate a highly varied landscape of app usage. In contrast, Nanchang’s centralized urban functions and more uniform daily schedules lead to more homogenized and consistent behavioral routines.

\begin{figure*}[!t]
    \centering
    \begin{minipage}[t]{0.49\linewidth}
        \centering
        \includegraphics[width=\linewidth]{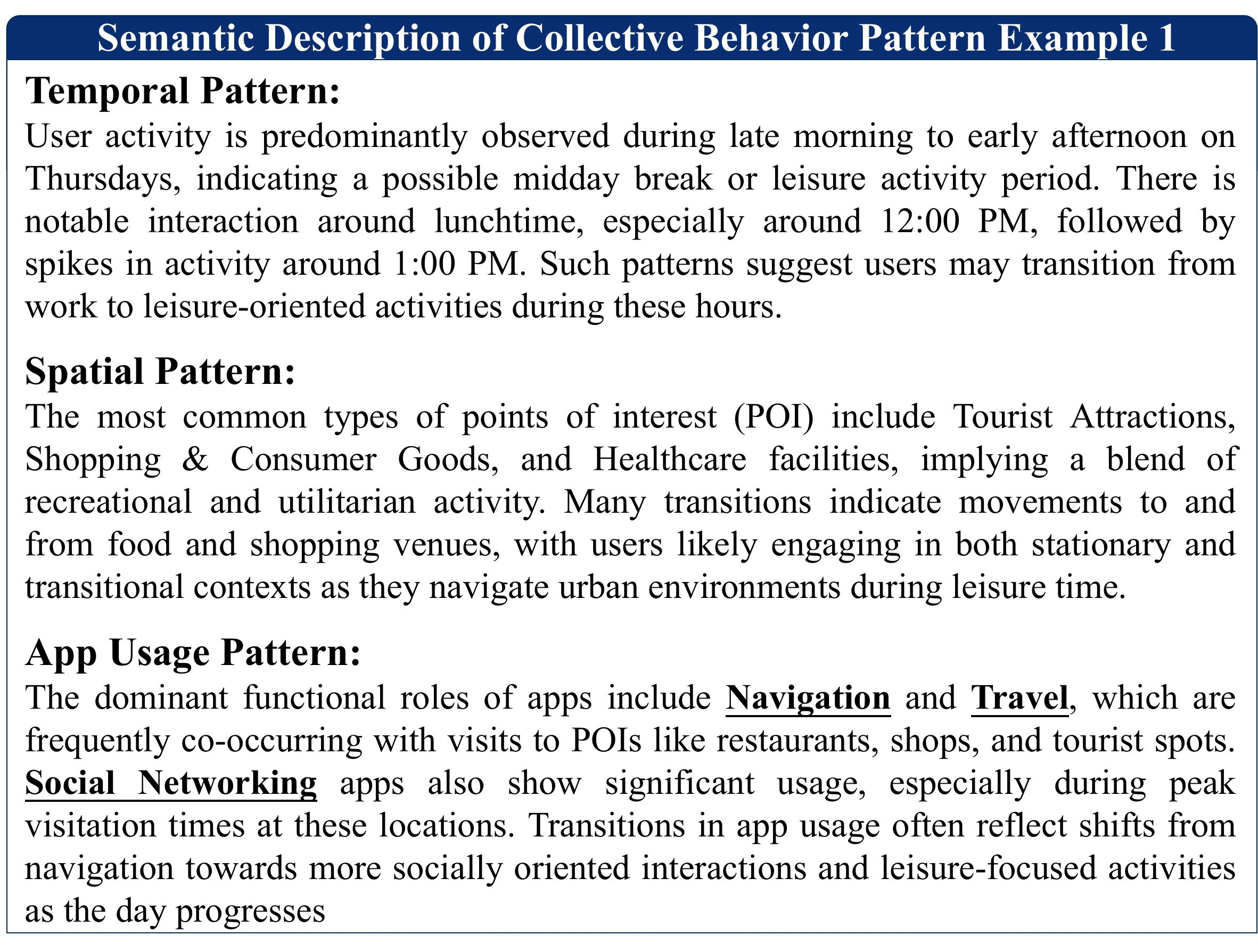}
        \caption*{(a) Example A of semantic description on Shanghai.}
    \end{minipage}
    \hfill
    \begin{minipage}[t]{0.49\linewidth}
        \centering
        \includegraphics[width=\linewidth]{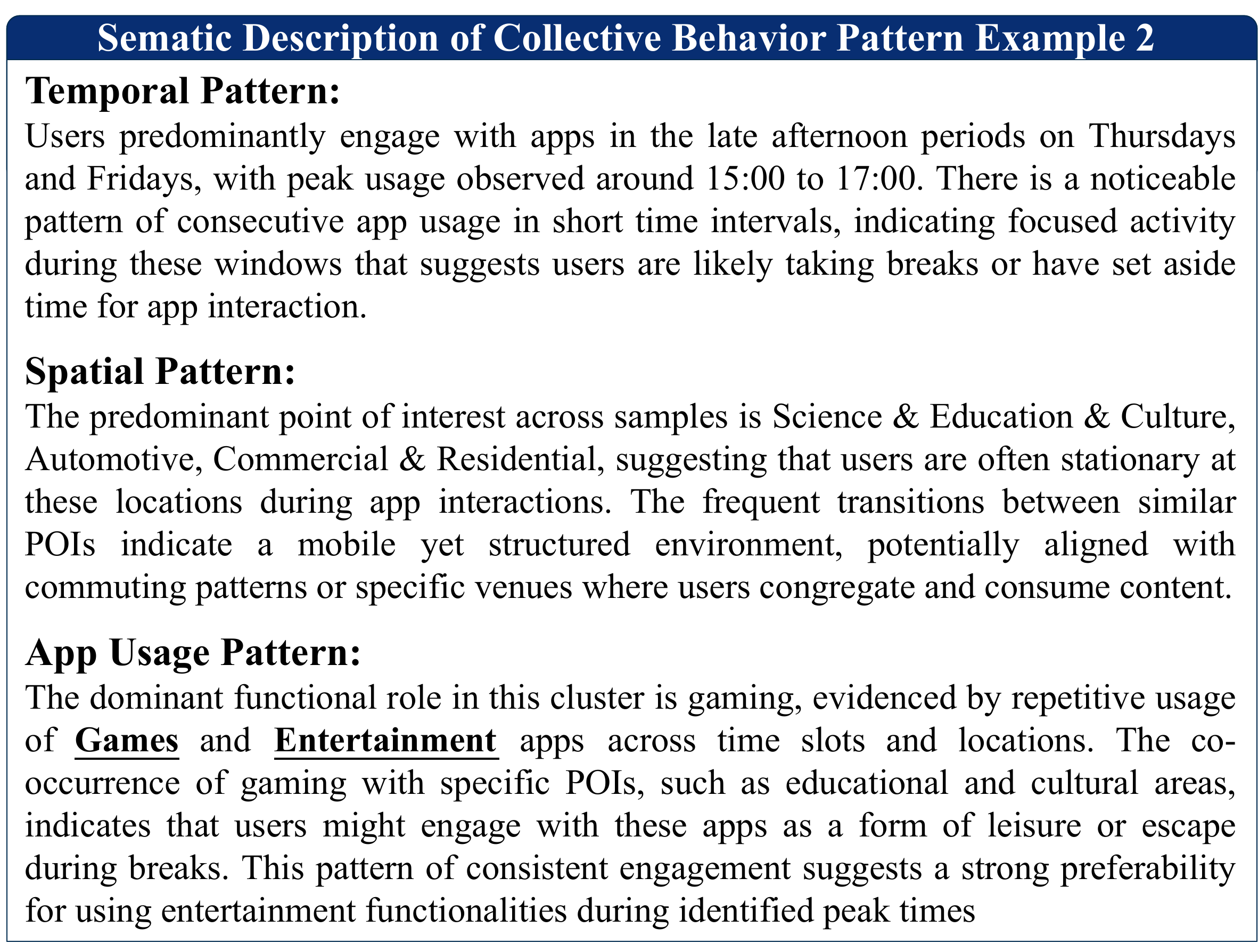}
        \caption*{(b) Example B of semantic description on Shanghai.}
    \end{minipage}

    \begin{minipage}[t]{0.49\linewidth}
        \centering
        \includegraphics[width=\linewidth]{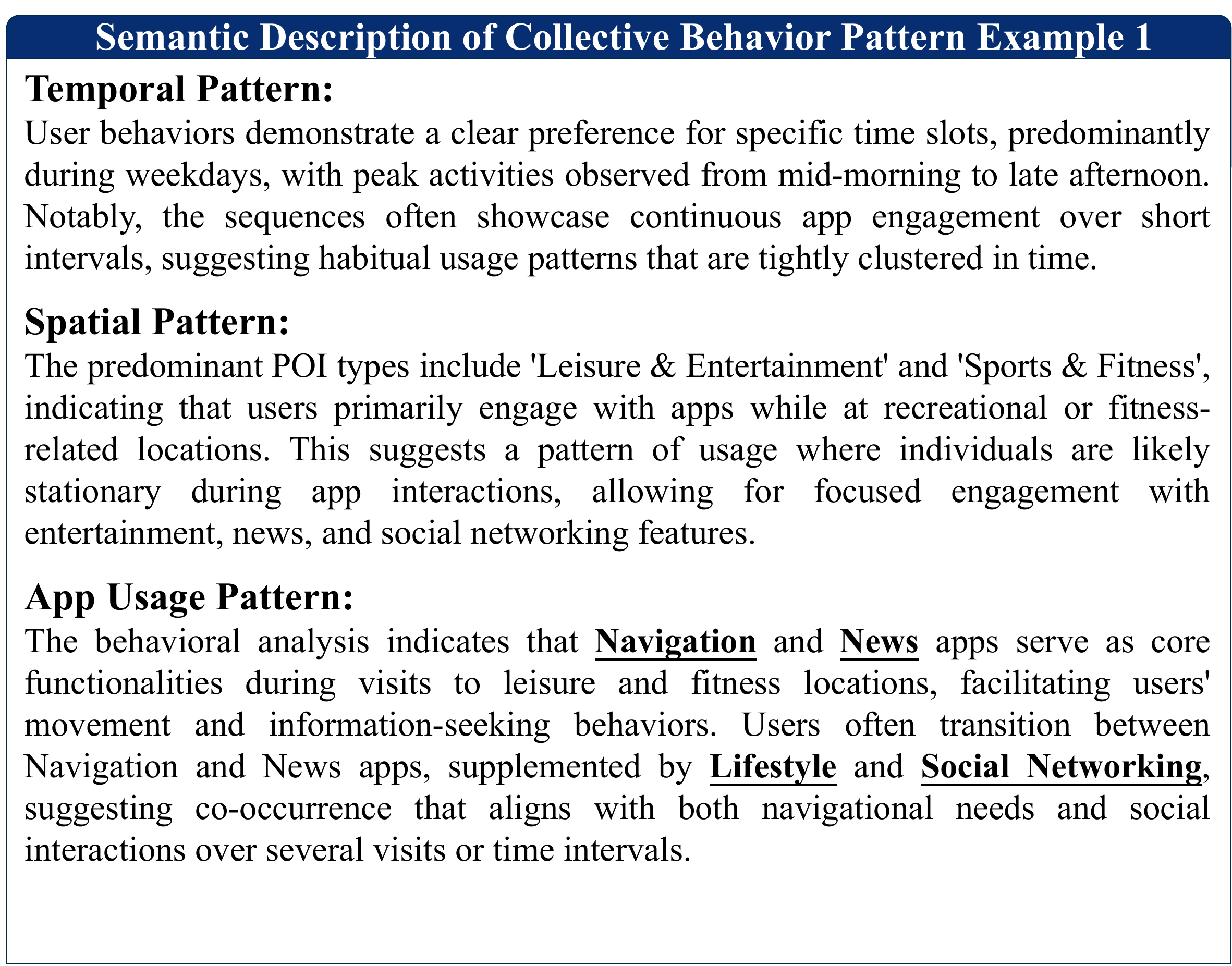}
        \caption*{(c) Example A of semantic description on Nanchang.}
    \end{minipage}
    \hfill
    \begin{minipage}[t]{0.49\linewidth}
        \centering
        \includegraphics[width=\linewidth]{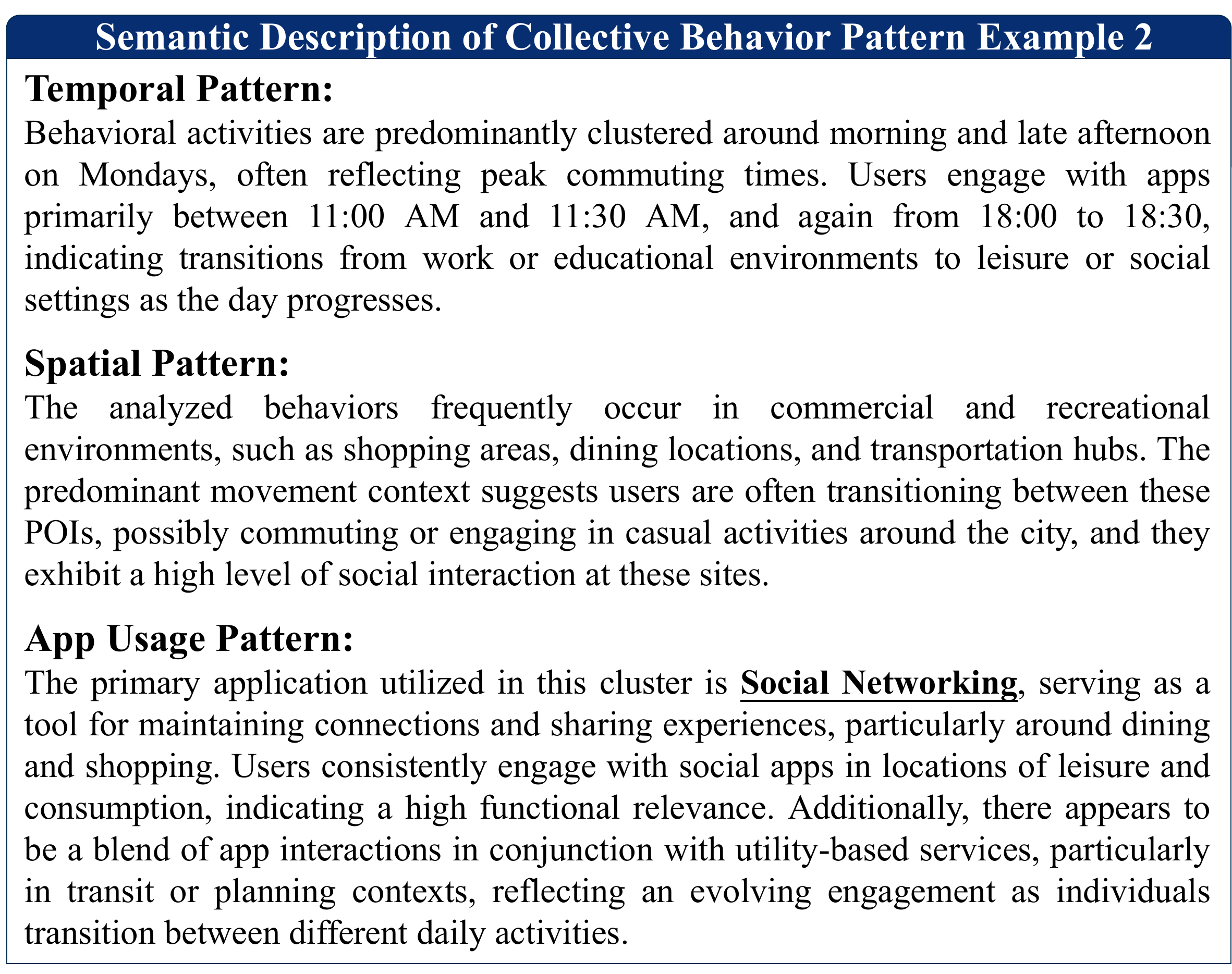}
        \caption*{(d) Example B of semantic description on Nanchang.}
    \end{minipage}
    \caption{Representative app usage behavior pattern semantic descriptions stored in the knowledge base $\mathcal{R}$.}
    \label{fig:kb_examples}
\end{figure*}

To further demonstrate the transferability of the knowledge base $\mathcal{R}$, we design two retrieval-augmented variants, LSTM-R and AppUsage2Vec-R, by integrating collective pattern retrieval into LSTM~\cite{hochreiter1997long} and AppUsage2Vec backbones~\cite{zhao2019appusage2vec}.
As illustrated in Table~\ref{tab:kb}, incorporating the knowledge base consistently improves performance across different backbone models on both datasets.
For instance, on Shanghai, LSTM-R improves ACC@1 and ACC@3 by $24.07\%$ and $36.05\%$, respectively, while AppUsage2Vec-R achieves gains of $7.28\%$ and $14.42\%$.
The results confirm the transferability of the knowledge base, and it can be seamlessly integrated into diverse backbones to enhance app usage prediction.
Additionally, Fig.~\ref{fig:kb_examples} illustrates representative semantic descriptions of common behavior patterns.

\section{Communication Overhead Analysis}
\label{app:overhead}
To provide a clear quantitative communication overhead analysis, we conduct detailed measurements of inference latency, communication overhead, and token consumption per app prediction and reflection on the Shanghai dataset. Input token consumption is measured based on user messages, excluding system prompts. Notably, the overall latency is still significantly smaller than the average duration of a single app usage session, which is typically on the order of tens of seconds~\cite{bohmer2011falling}.
Moreover, improvements in hardware and system optimization are expected to further reduce the computation time.
We perform an additional analysis on the Shanghai dataset to explore the impact of reducing the reflection frequency on latency, communication overhead, and token consumption.
The results in Table~\ref{tab:overhead_freq} show that decreasing the reflection frequency can significantly reduce the overall cost while maintaining competitive prediction performance.
This demonstrates that our framework provides a flexible trade-off between performance and efficiency, making it more practical for real-world deployment.

\begin{table}[!htbp]
    \centering
    \renewcommand{\arraystretch}{1.15}
    \footnotesize
    \resizebox{\columnwidth}{!}{
    \begin{tabular}{l|cccc}
    \toprule
    \multirow{2}{*}{\makecell[l]{Reflection \\ Frequency}} & Every & Every 2 & Every 5 & Every 10 \\
                                          & Prediction & Predictions & Predictions & Predictions \\
    \midrule
    Latency (s)      & $7.32_{\pm 1.44}$       & $3.64_{\pm 2.23}$      & $2.82_{\pm 1.29}$      & $2.43_{\pm 0.98}$ \\
    Comm. (s)        & $1.28_{\pm 0.26}$       & $0.64_{\pm 0.45}$      & $0.43_{\pm 0.31}$      & $0.37_{\pm 0.22}$ \\
    Tokens           & $1372.47_{\pm 107}$  & $862.99_{\pm 390}$  & $587.84_{\pm 280}$  & $558.33_{\pm 180}$ \\
    ACC@1            & $0.4502_{\pm 0.0043}$   & $0.4458_{\pm 0.0046}$  & $0.4312_{\pm 0.0041}$  & $0.4101_{\pm 0.0047}$ \\
    \bottomrule
    \end{tabular}
    }
\caption{Impact of reflection frequency on inference latency (Latency), communication overhead (Comm.), token consumption (Tokens), and ACC@1 on the Shanghai dataset.}
\label{tab:overhead_freq}
\end{table}



\subsection{Computational Cost Comparison}
\label{app:cost_comparison}
We compare model calls, input/output token usage, maximum context length, and sequential reasoning rounds across methods in Table~\ref{tab:cost_comparison}.
Despite requiring more model calls (9.6 versus 5.4) for knowledge base update and reflection, AgentApp consumes only 1372.47 reported tokens compared with 1665.82 for Single-agent, reducing token usage by 17.61\%.
It also improves ACC@1 on Shanghai by 12.24\% relative to Single-agent (Table~\ref{tab:ablation}).

\begin{table}[!htbp]
    \centering
    \footnotesize
    \setlength{\tabcolsep}{3pt}
    \resizebox{\columnwidth}{!}{%
    \begin{tabular}{lrrrr}
        \toprule
        Method & Calls & In/Out tokens & Max ctx & Rounds \\
        \midrule
        SMAUG & 3.9 & 566.44/116.80 & 657 & 1 \\
        MAPLE & 3.8 & 478.18/102.31 & 599 & 2 \\
        PIGEON & 4.1 & 788.12/225.62 & 881 & 1 \\
        Single-agent & 5.4 & 1111.25/554.57 & 2750 & 3 \\
        \rowcolor{gray!20}
        AgentApp & 9.6 & 965.98/406.49 & 1464 & 3 \\
        \bottomrule
    \end{tabular}
    }
    \caption{Computational cost comparison. In/Out tokens report input/output token usage; Max ctx denotes maximum context length; Rounds denotes sequential reasoning rounds.}
    \label{tab:cost_comparison}
\end{table}

\section{Case Analysis}
\label{app:case_analysis}
\begin{figure*}[!t]
    \centering
    \begin{minipage}[t]{0.485\linewidth}
        \includegraphics[width=\linewidth,trim=0 1477bp 0 0,clip]{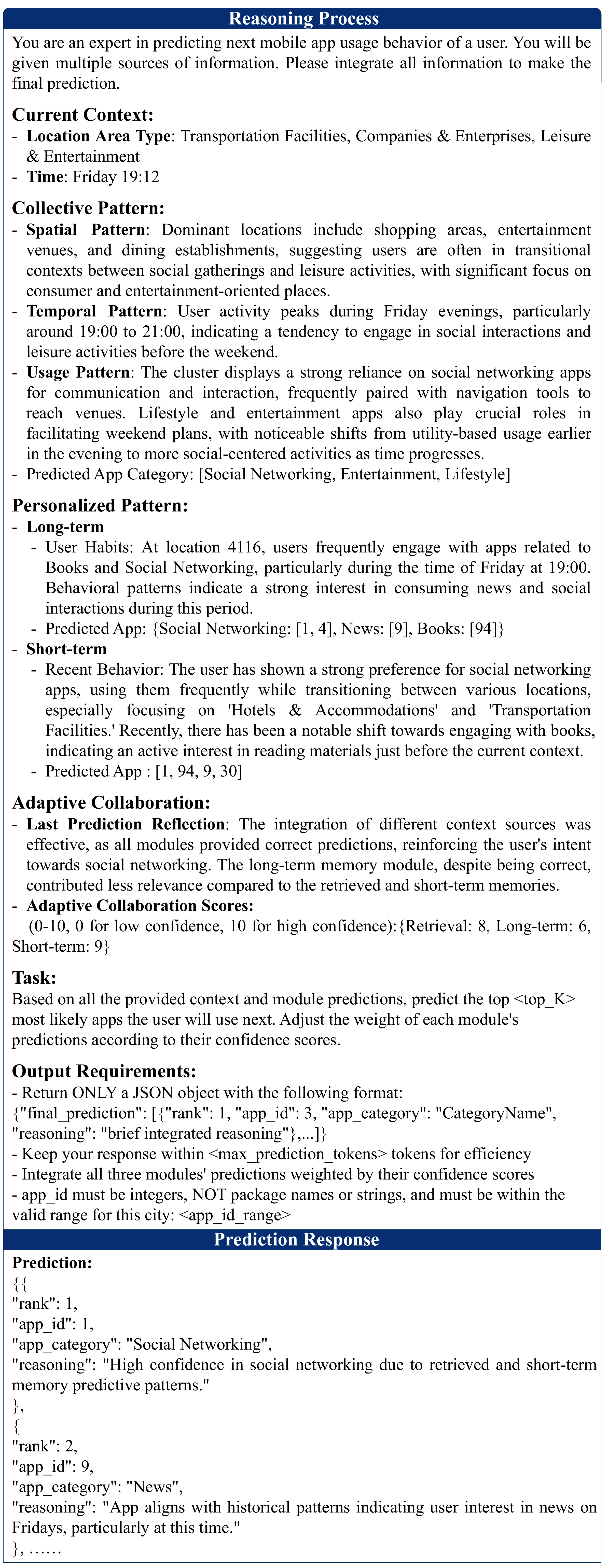}
    \end{minipage}
    \hfill
    \begin{minipage}[t]{0.485\linewidth}
        \includegraphics[width=\linewidth,trim=0 0 0 1479bp,clip]{figure/reasoning_case.pdf}
    \end{minipage}
    \caption{A reasoning case of AgentApp, illustrating the collaborative prediction and reflection process of the four agents.}
    \label{fig:case_study}
\end{figure*}

We provide a reasoning case to illustrate how agents in AgentApp collaborate to generate interpretable predictions.
As shown in Fig.~\ref{fig:case_study}, the collective pattern builder retrieves a shared behavior pattern that matches the current spatiotemporal context, indicating that users in this scenario typically engage with social networking and news-related apps.
The personalized pattern profiler further provides user-specific signals: the long-term profile shows a stable preference for social networking apps, especially App~1 and App~4, while the short-term profile reveals a strong recent tendency toward social networking, suggesting an active social intent.
Guided by the adapted collaboration scores, the app usage predictor balances collective patterns and personalized signals and performs integrated reasoning under the given task constraints.
As a result, the predictor outputs a ranked list of candidates, with App~1 from the social networking category selected as the top prediction.
This case study demonstrates that AgentApp effectively combines collective knowledge and personalized context through adaptive collaboration, enabling accurate predictions with clear reasoning.

\section{Reflection Prompts and Sensitivity Analysis}
\label{app:reflection_prompts}

\paragraph{Reflection Prompt Design.}
The reflection prompts (Appendix~\ref{app:prompt_templates}) are designed to assess source-specific
prediction correctness, contextual evidence quality, and
historical performance. Specifically, $R_{\mathrm{col}}$ and
$R_{\mathrm{per}}$ provide textual guidance for refining
collective patterns and personalized memories, respectively.
$R_{\mathrm{app}}$ additionally contains reliance scores ranging
from 0 to 10, directly generated by the LLM without an explicit
text-to-score mapping function. These scores and semantic
guidance are incorporated into subsequent prediction prompts
to facilitate adaptive collaboration.

\paragraph{Prompt Sensitivity Analysis.}
To investigate the sensitivity of AgentApp to prompt variations,
we evaluate three prompt settings on the Shanghai dataset:
\textbf{Original}, \textbf{Paraphrased} (rephrasing instructions
while preserving their semantic meaning), and \textbf{Reordered}
(rearranging prompt components without changing their content).

\begin{table}[htbp]
    \centering
    \small
    \begin{tabular}{lcc}
        \toprule
        Prompt Variant & ACC@1 & MRR@3 \\
        \midrule
        Original    & 0.4502 & 0.5595 \\
        Paraphrased & 0.4502 & 0.5594 \\
        Reordered   & 0.4500 & 0.5593 \\
        \bottomrule
    \end{tabular}
    \caption{Sensitivity analysis of reflection prompts.}
    \label{tab:prompt_sensitivity}
\end{table}

As shown in Table~\ref{tab:prompt_sensitivity}, both prompt
variations yield comparable performance to the original
setting, with absolute differences not exceeding 0.0002.
These results suggest that AgentApp is robust to the evaluated
variations in prompt wording and structure.

\section{Reliability of Collaboration Scores}
\label{app:score_reliability}

\paragraph{Score Stability.}
For each dataset, we randomly sample 100 prediction cases and invoke the reflector five times per case with identical inputs.
We compute each source's score SD across invocations and average over cases and the three sources (collective, long-term, and short-term).

\paragraph{Score Validity.}
We independently measure each source's contribution by leave-one-source-out ablation:
\begin{equation}
    \Delta_{i,j} = M_i(\mathcal{C}_i) - M_i(\mathcal{C}_i \setminus \{C_{i,j}\}),
    \label{eq:source_contribution}
\end{equation}
where $\mathcal{C}_i$ contains all sources for case $i$, $C_{i,j}$ is source $j$, and $M_i$ is ground-truth RR@5 (zero outside the top five).
Collaboration scores are neutralized and semantic guidance is fixed during these comparisons.
We compute Spearman correlation over 300 score--contribution pairs per dataset (100 cases $\times$ three sources).
Top-source agreement measures how often the highest-scored source has the largest contribution.

\begin{table}[htbp]
    \centering
    \small
    \begin{tabular}{lcc}
        \toprule
        Metric & SH & NC \\
        \midrule
        Score SD $\downarrow$ & 0.19 & 0.17 \\
        Spearman $\rho$ $\uparrow$ & 0.50 & 0.45 \\
        Top-source agreement $\uparrow$ & 56\% & 48\% \\
        \bottomrule
    \end{tabular}
    \caption{Reliability of LLM-generated collaboration scores.}
    \label{tab:score_reliability}
\end{table}

Table~\ref{tab:score_reliability} supports using the scores as stable adaptive guidance rather than precise source-importance estimates.

\section{Reflection Effect Analysis}
\label{app:re_analysis}

\begin{figure}[!b]
    \centering
    \includegraphics[width=\linewidth]{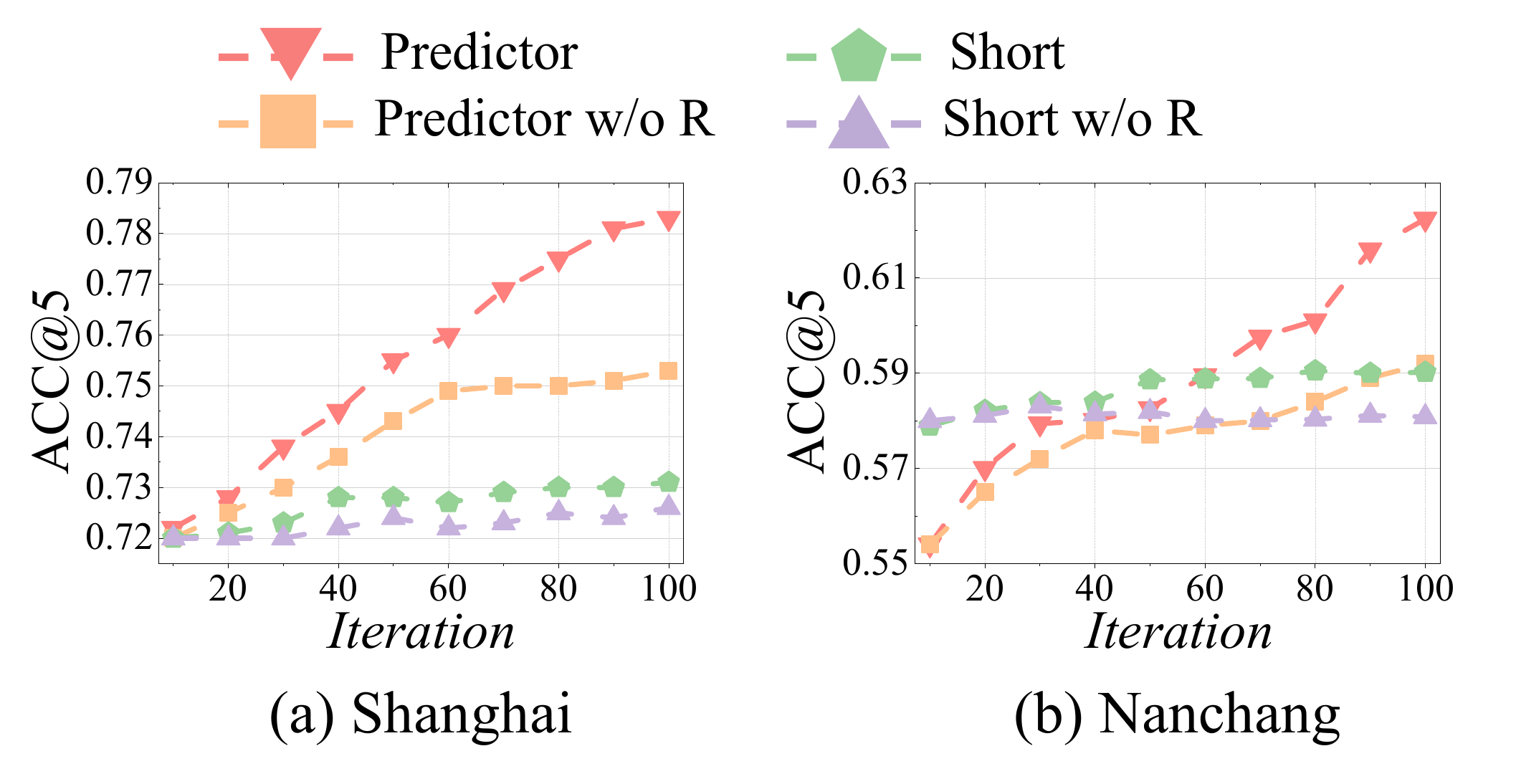}
    \caption{Effect of the reflection mechanism on the app usage predictor and short-term personalized pattern profiler. The horizontal axis denotes prediction iterations, and the vertical axis denotes app prediction ACC@5.}
    \label{fig:reflection_app}
\end{figure}

\begin{figure*}[!t]
    \centering
    \begin{minipage}[t]{0.485\linewidth}
        \centering
        \includegraphics[width=\linewidth]{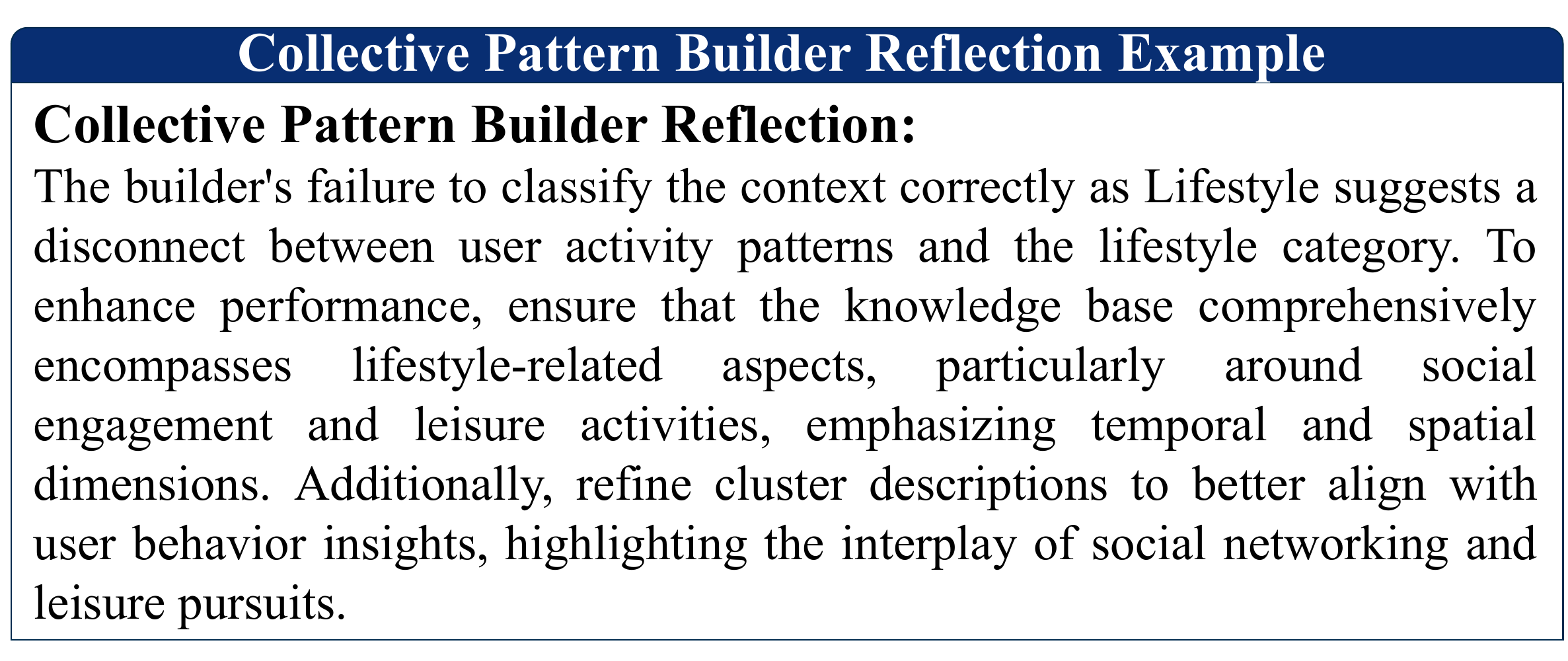}
        \caption*{(a) Collective Pattern Builder reflection case}
    \end{minipage}
    \hfill
    \begin{minipage}[t]{0.485\linewidth}
        \centering
        \includegraphics[width=\linewidth]{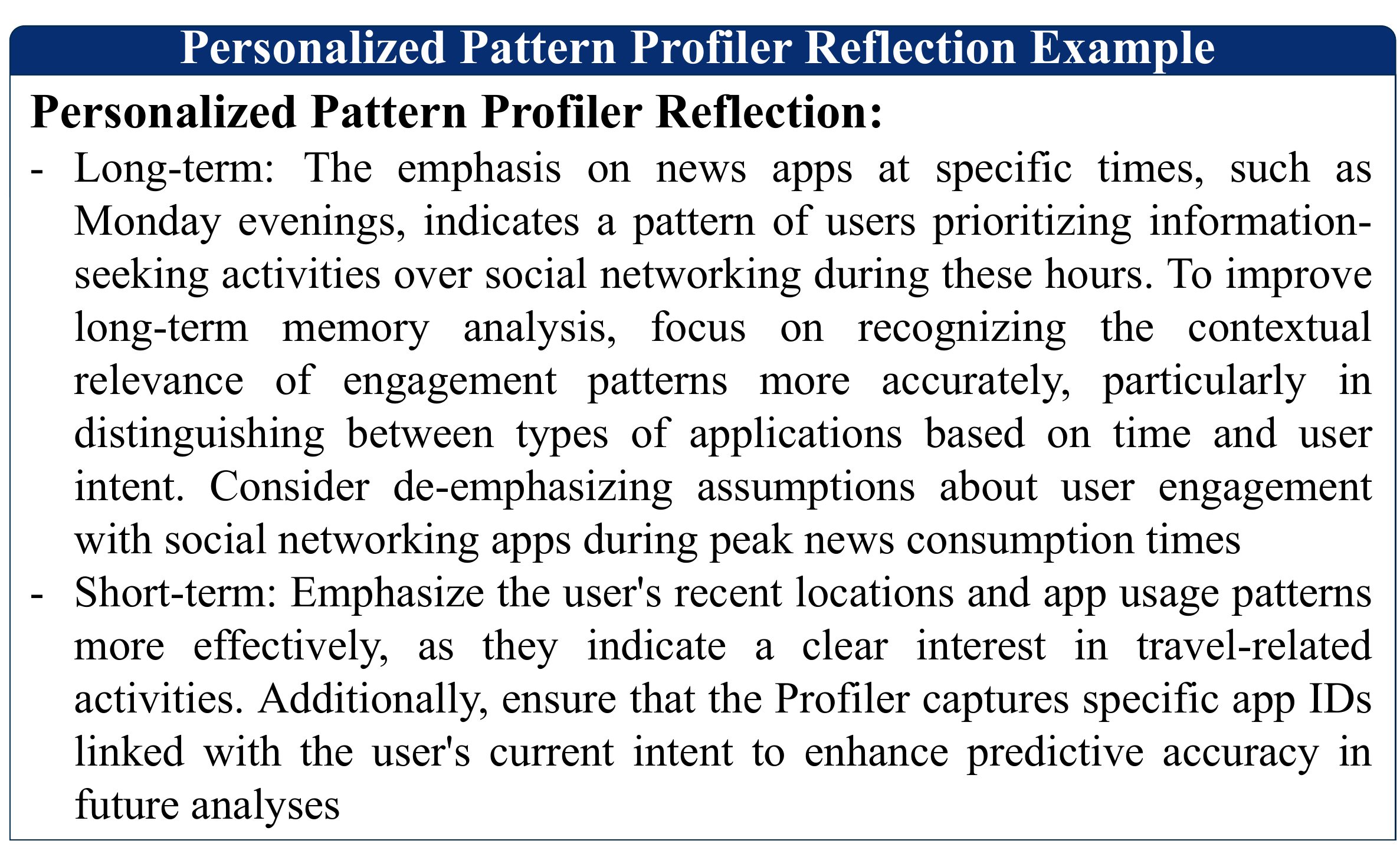}
        \caption*{(b) Personalized Pattern Profiler reflection case}
    \end{minipage}
    \caption{Representative reflection cases on the collective pattern builder and personalized pattern profiler, showing how reflection refines semantic descriptions, memory summarization, and collaboration adaptation for specific predictions.}
    \label{fig:reflection_case}
    \label{app:reflection_examples}
\end{figure*}

We evaluate reflection by enabling or disabling only the adaptive collaboration reflector on Shanghai and Nanchang and tracking performance across prediction iterations.
We report app prediction ACC@5 for the long- and short-term personalized pattern profilers and the app usage predictor, and app category prediction ACC@5 for the collective pattern builder.
As shown in Fig.~\ref{fig:reflection_app}, reflection consistently improves performance, with the curves progressively diverging from those without reflection.
This supports the role of feedback in refining collective patterns and personalized memories and calibrating reliance on contextual sources.

Fig.~\ref{fig:reflection_case} provides representative reflection cases for the collective pattern builder and personalized pattern profiler.
The signals $R_{\mathrm{col}}$ and $R_{\mathrm{per}}$ provide natural-language guidance, while $R_{\mathrm{app}}$ includes semantic feedback and adaptive collaboration scores generated directly by the LLM.
These cases illustrate how reflection refines behavior semantics and memory summaries and adjusts source reliance, including excessive reliance on collective patterns at the expense of personalized habits.

\subsection{Reflection Reliability}
\label{app:reflection_reliability}
The reflector examines source predictions, supporting evidence, ground truth, and success streaks, producing semantic feedback and scores on a 0--10 scale for the next predictor prompt.
We assess its reliability using 200 human-labeled failed predictions, comprising 100 useful and 100 unhelpful contexts.
Table~\ref{tab:reflection_reliability} reports the direction of score changes for each context type.

\begin{table}[!htbp]
    \centering
    \small
    \begin{tabular}{lrrrr}
        \toprule
        Context & $N$ & Up & Same & Down \\
        \midrule
        Useful & 100 & 87\% & 11\% & 2\% \\
        Unhelpful & 100 & 0\% & 43\% & 57\% \\
        \bottomrule
    \end{tabular}
    \caption{Reflection score changes in human-labeled failed predictions. Percentages are computed within each context type.}
    \label{tab:reflection_reliability}
\end{table}

Scores increase for 87\% of useful contexts and decrease for 57\% of unhelpful contexts, with no increases for unhelpful contexts.
These results support the reflector's ability to distinguish useful from unhelpful evidence even when the final prediction fails, assessing reflection reliability beyond final correctness.

\subsection{Conflict Resolution}
\label{app:conflict_resolution}
We further examine conflict resolution on a sampled subset.
Table~\ref{tab:conflict_resolution} compares ACC@1 between AgentApp and its variant without the reflector for agreement and disagreement cases.
Reflection improves ACC@1 by 22.99 percentage points under disagreement, compared with 5.75 percentage points under agreement, suggesting a larger contribution when sources conflict.

\begin{table}[!htbp]
    \centering
    \small
    \begin{tabular}{lrr}
        \toprule
        Setting & AgentApp & w/o Reflector \\
        \midrule
        Agreement & 0.7792 & 0.7217 \\
        Disagreement & 0.4091 & 0.1792 \\
        \bottomrule
    \end{tabular}
    \caption{ACC@1 on agreement and disagreement cases from a sampled subset.}
    \label{tab:conflict_resolution}
\end{table}

In one case, collective knowledge correctly favored \emph{Live Streaming}, while personal sources favored \emph{Shopping}/\emph{Video}.
The reflector increased the collective reliance score from 3 to 6 and decreased the short-term reliance score from 8 to 7, illustrating conflict-aware adjustment of source reliance.

\input{prompt_templates}

%% file: prompt_templates.tex
\onecolumn
\nolinenumbers
\captionsetup{font=footnotesize,hypcap=false,justification=centering,skip=3pt}
\section{Prompt Templates}
\label{app:prompt_templates}
{\small
The eight templates specify each agent's role, context, task, output format, and constraints (Figs.~\ref{fig:prompt_template_1}--\ref{fig:prompt_template_8}). Curly-braced placeholders denote runtime inputs. Reflection uses past outcomes only. Read columns top to bottom, then left to right.
\par}

\newcommand{\agentapppromptpanel}[3]{%
    \begin{minipage}[t]{\linewidth}
        \centering
        \raisebox{-\height}{#1}
        \captionof{figure}{#2}\label{#3}
    \end{minipage}%
}
\newcommand{\agentapppromptcontinued}[3]{%
    \begin{minipage}[t]{\linewidth}
        \centering
        \captionsetup{type=figure}\ContinuedFloat
        \raisebox{-\height}{#1}
        \caption{#2}\label{#3}
    \end{minipage}%
}

\noindent
\begin{minipage}[t]{0.485\textwidth}
    \centering
    \agentapppromptpanel{\includegraphics[width=192pt,trim=0 66bp 16bp 12bp,clip]{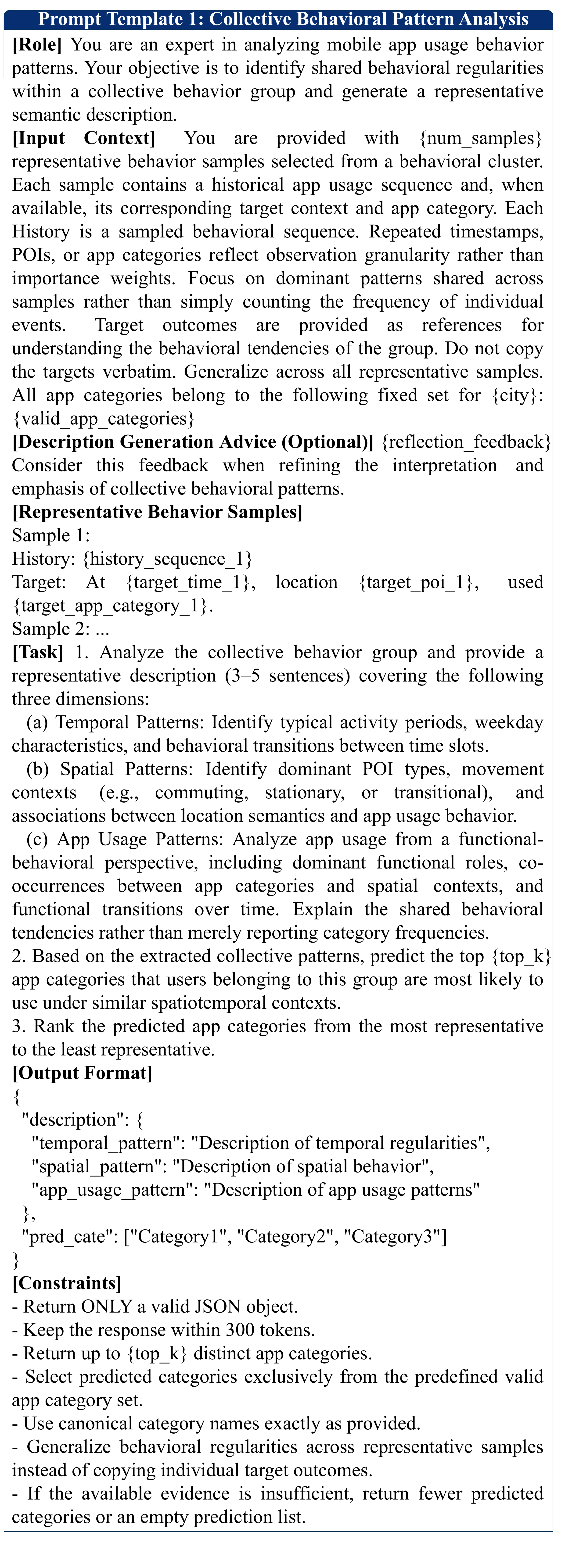}}
        {Collective pattern analysis prompt.}{fig:prompt_template_1}
    \par
    \agentapppromptpanel{\includegraphics[width=192pt,trim=0 2473bp 5bp 12bp,clip]{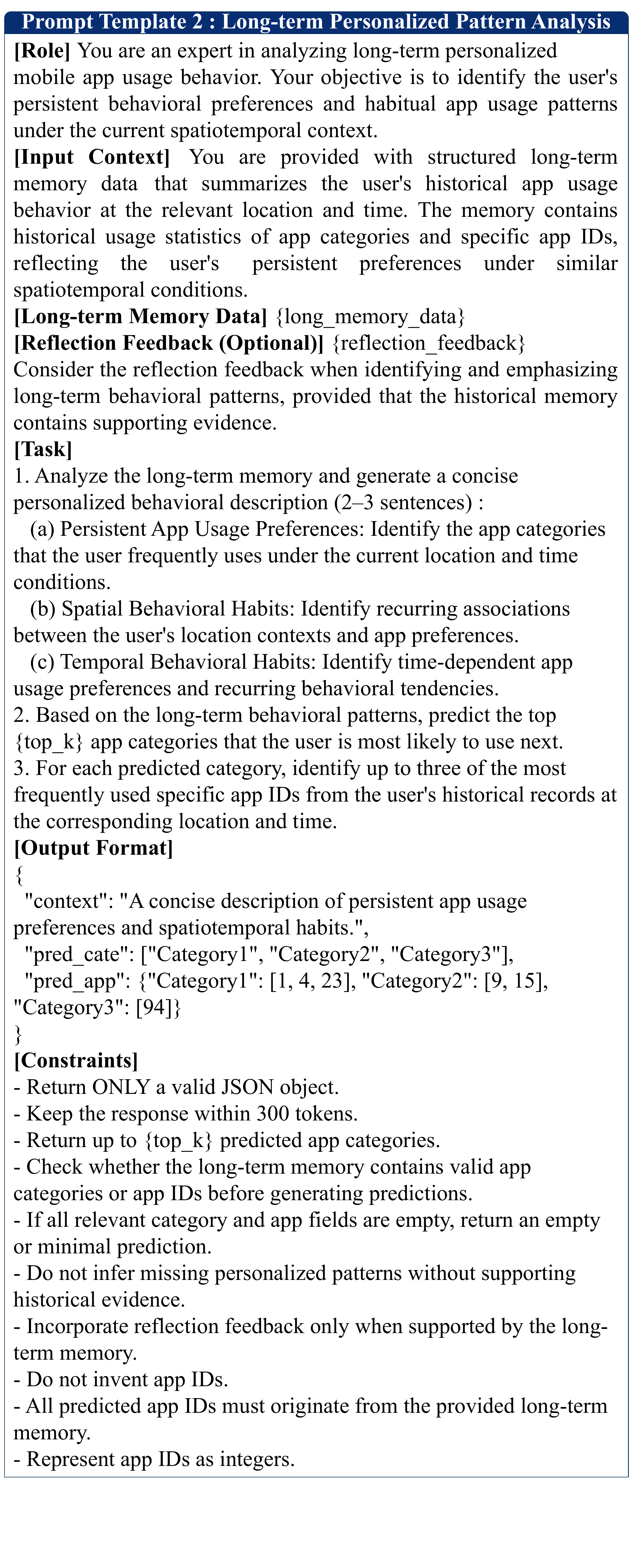}}
        {Long-term pattern analysis prompt.}{fig:prompt_template_2}
\end{minipage}\hfill
\begin{minipage}[t]{0.485\textwidth}
    \centering
    \agentapppromptcontinued{\includegraphics[width=192pt,trim=0 155bp 5bp 359bp,clip]{figure/prompt_temp2.pdf}}
        {Long-term pattern analysis prompt (continued).}{fig:prompt_template_2_continued}
    \par
    \agentapppromptpanel{\includegraphics[width=192pt,trim=0 1704bp 0 12bp,clip]{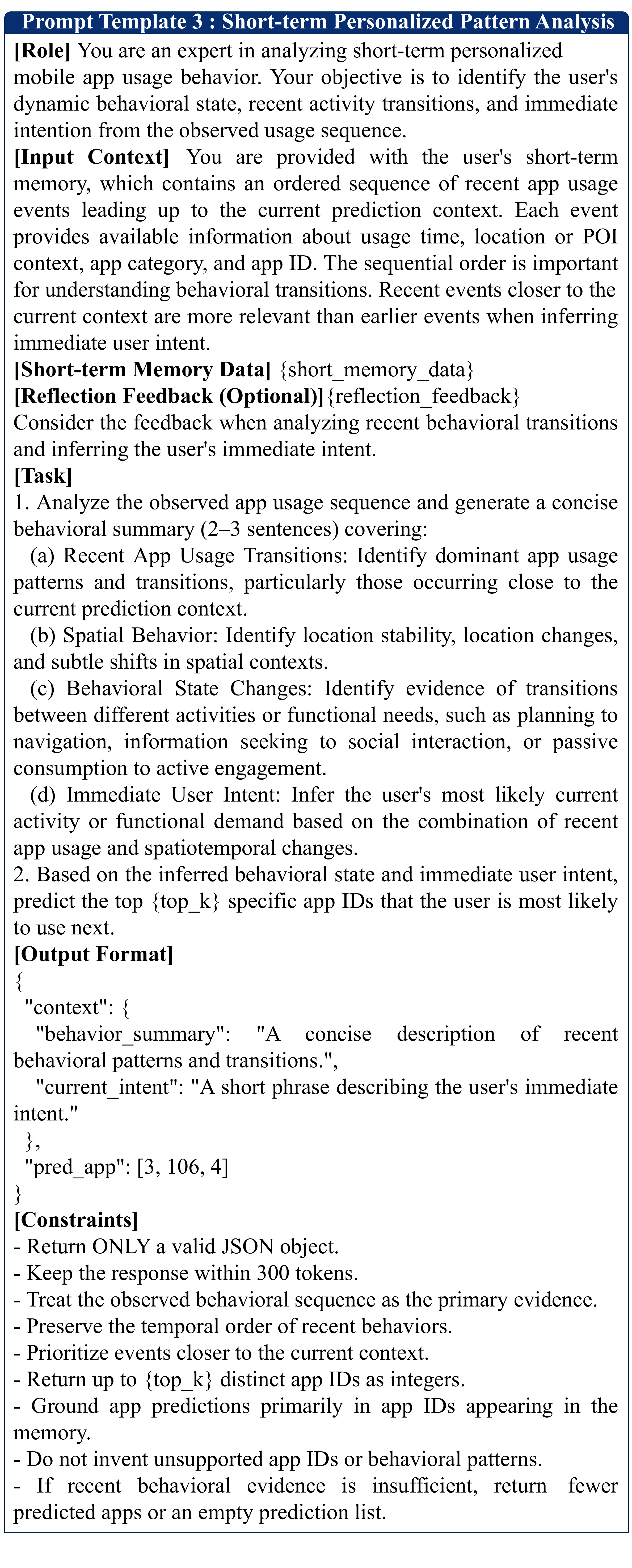}}
        {Short-term pattern analysis prompt.}{fig:prompt_template_3}
\end{minipage}
\par

\clearpage
\noindent
\begin{minipage}[t]{0.485\textwidth}
    \centering
    \agentapppromptcontinued{\includegraphics[width=192pt,trim=0 55bp 0 1128bp,clip]{figure/prompt_temp3.pdf}}
        {Short-term pattern analysis prompt (continued).}{fig:prompt_template_3_continued}
    \par
    \agentapppromptpanel{\includegraphics[width=192pt,trim=0 2103bp 0 12bp,clip]{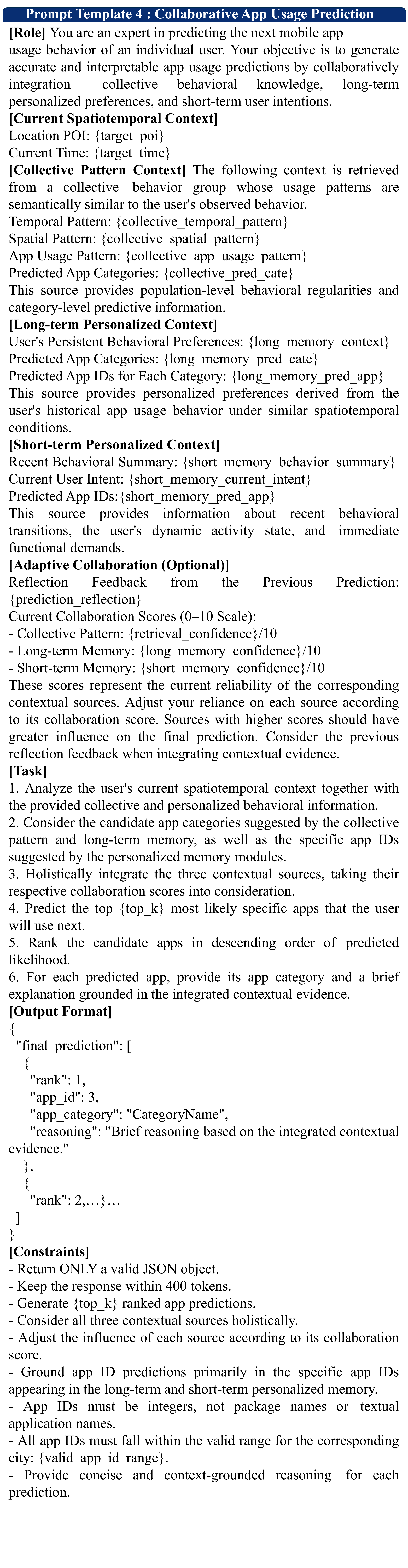}}
        {App usage prediction prompt.}{fig:prompt_template_4}
\end{minipage}\hfill
\begin{minipage}[t]{0.485\textwidth}
    \centering
    \agentapppromptcontinued{\includegraphics[width=192pt,trim=0 175bp 0 2280bp,clip]{figure/prompt_temp4.pdf}}
        {App usage prediction prompt (continued).}{fig:prompt_template_4_continued}
    \par
    \agentapppromptpanel{\includegraphics[width=192pt,trim=0 57bp 7bp 12bp,clip]{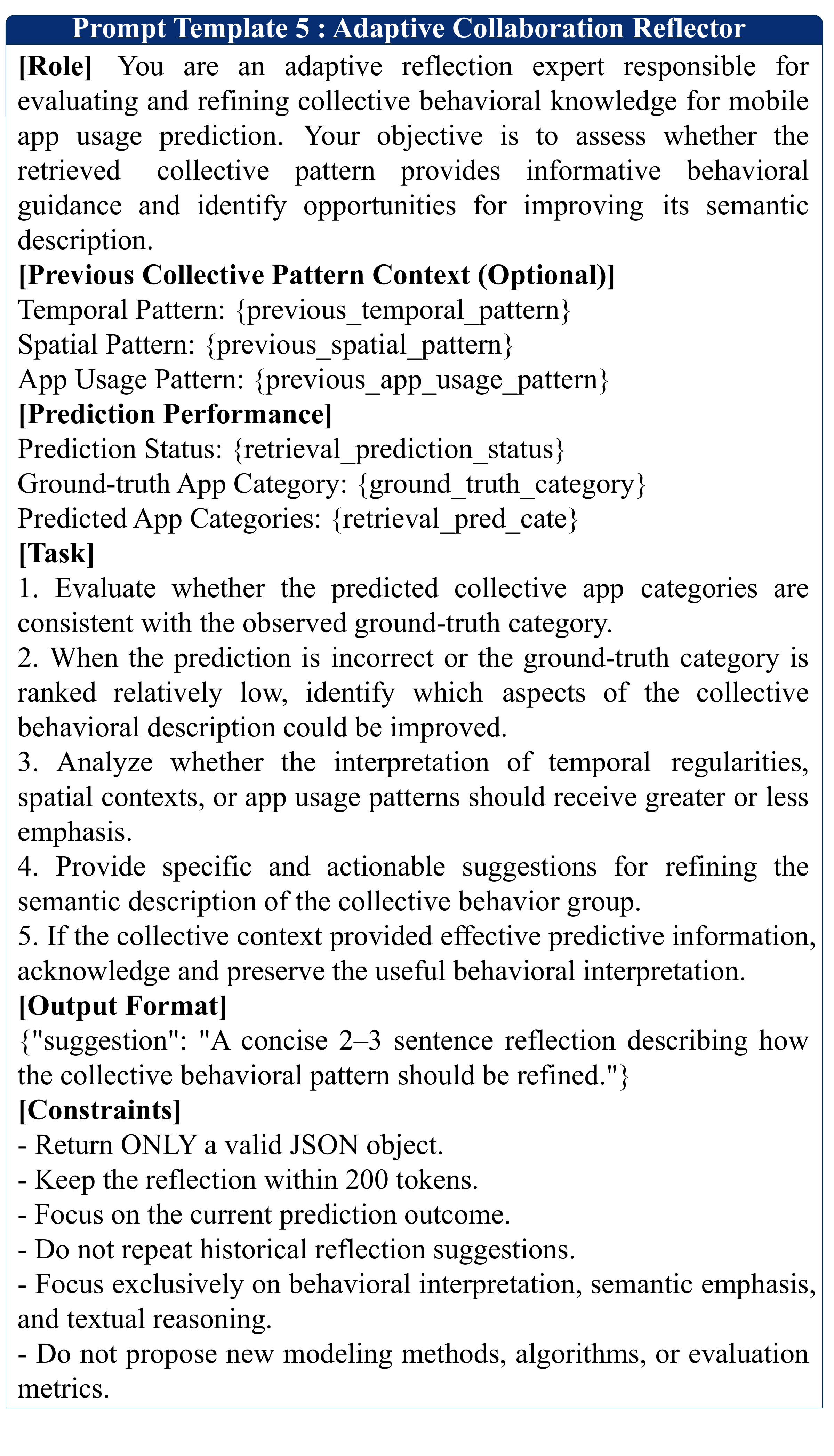}}
        {Collective pattern reflection prompt.}{fig:prompt_template_5}
\end{minipage}
\par

\clearpage
\noindent
\begin{minipage}[t]{0.485\textwidth}
    \centering
    \agentapppromptpanel{\includegraphics[width=192pt,trim=2bp 50bp 0 8bp,clip]{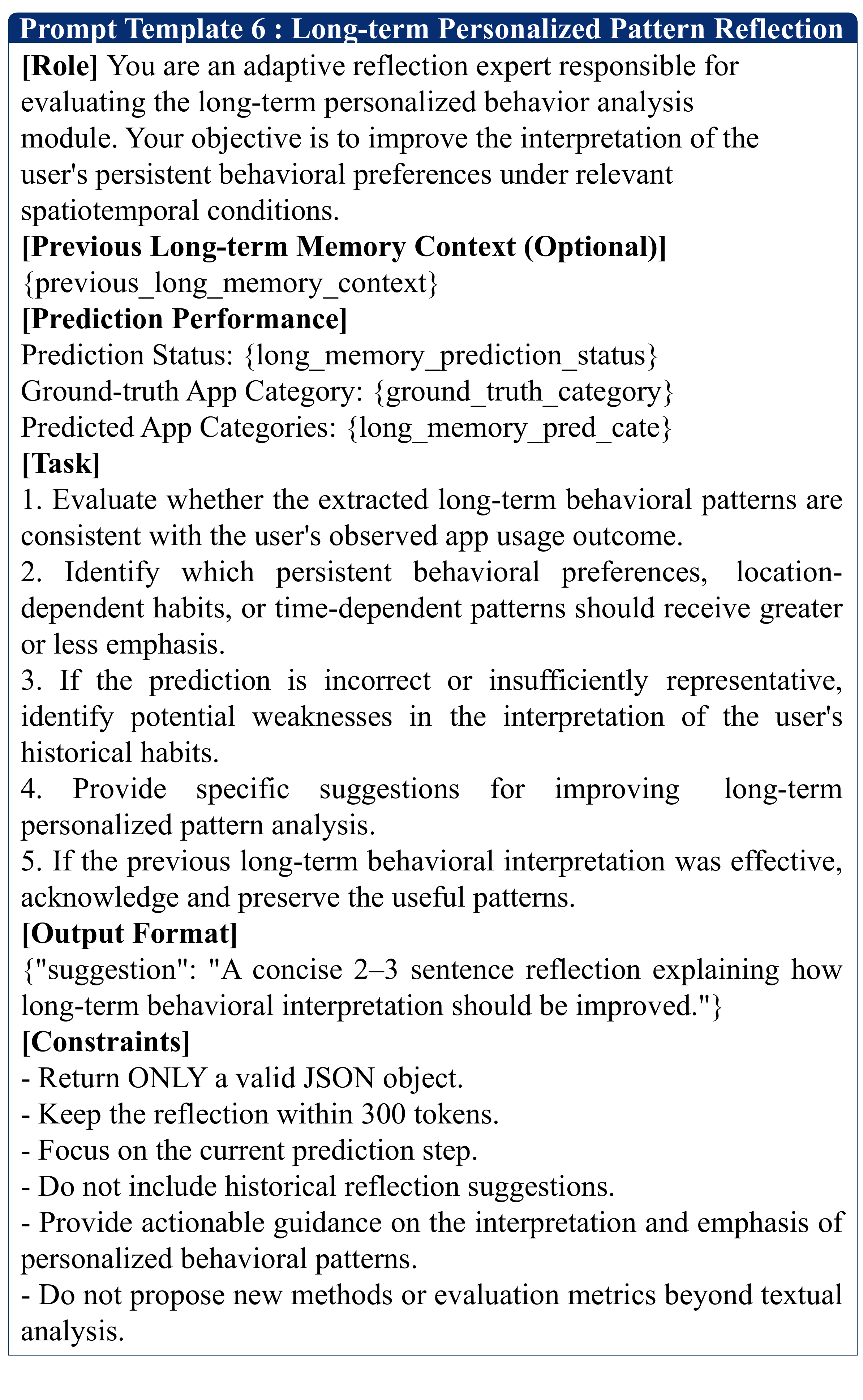}}
        {Long-term reflection prompt.}{fig:prompt_template_6}
    \par
    \agentapppromptpanel{\includegraphics[width=192pt,trim=2bp 59bp 6bp 8bp,clip]{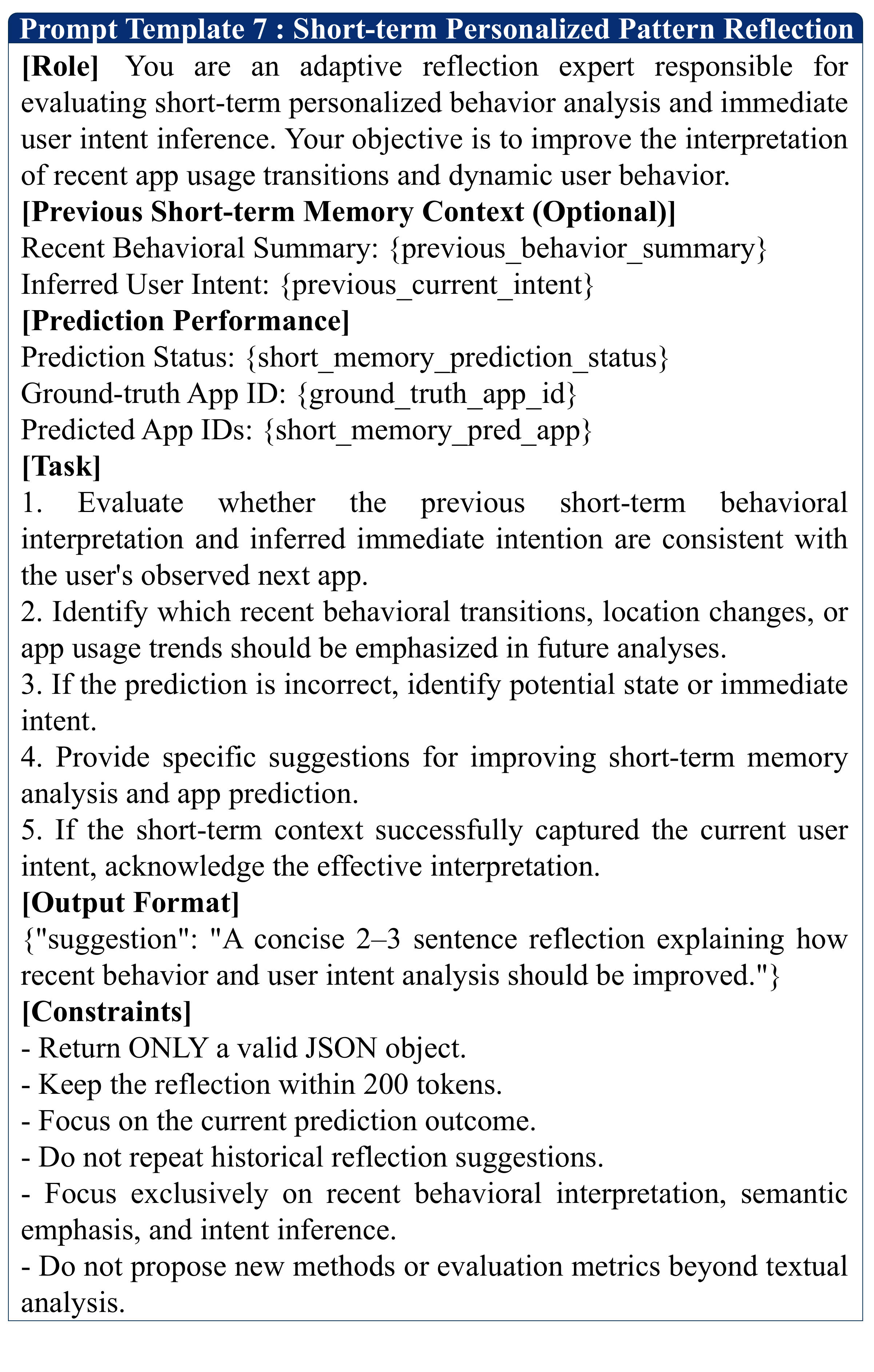}}
        {Short-term reflection prompt.}{fig:prompt_template_7}
\end{minipage}\hfill
\begin{minipage}[t]{0.485\textwidth}
    \centering
    \agentapppromptpanel{\includegraphics[width=192pt,trim=0 35bp 0 8bp,clip]{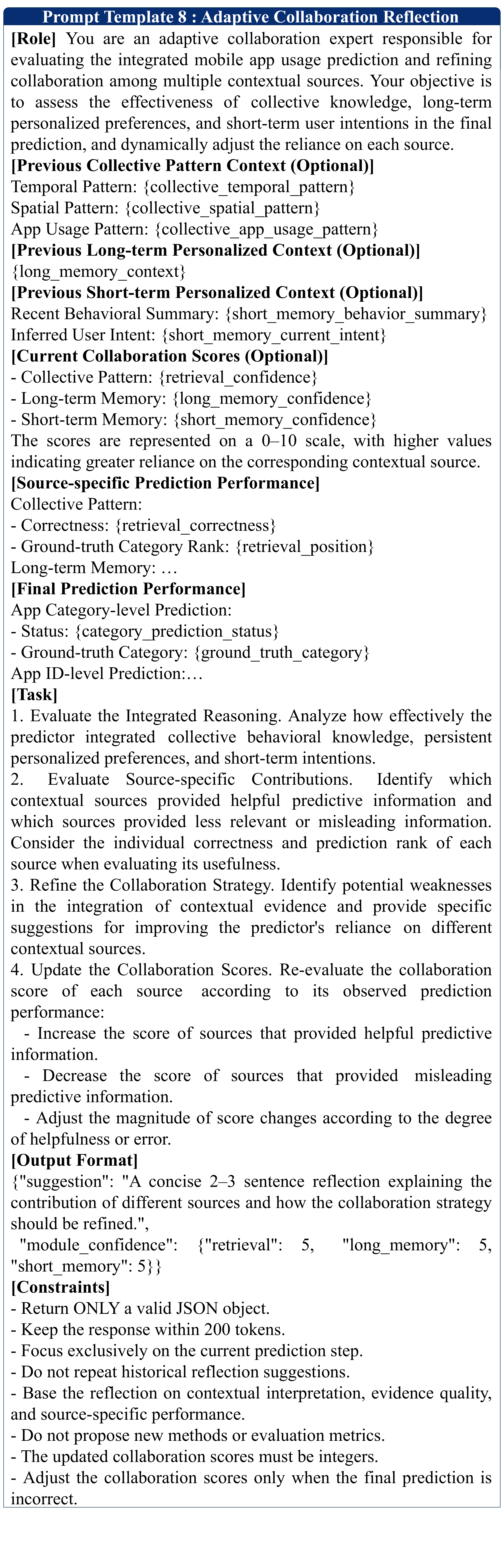}}
        {Adaptive collaboration reflection prompt.}{fig:prompt_template_8}
\end{minipage}
\par